\pdfoutput=1
\PassOptionsToPackage{table}{xcolor}
\documentclass{article}

\usepackage{iclr2027_conference,times}
\iclrfinalcopy

\usepackage[utf8]{inputenc}
\usepackage[T1]{fontenc}
\usepackage{hyperref}
\hypersetup{pdftitle={When Does Noise Sensitivity Reveal Head-Accessible Shortcuts?},pdfauthor={Rajeev Ranjan Dwivedi, Mohammedkaif Mohammedrafiq Kalagond, Vinod K. Kurmi}}
\usepackage{url}
\usepackage{booktabs}
\usepackage{amsfonts}
\usepackage{amsmath}
\usepackage{amssymb}
\usepackage{mathtools}
\usepackage{amsthm}
\usepackage{nicefrac}
\usepackage{microtype}
\usepackage[table]{xcolor}
\usepackage{graphicx}
\usepackage{subcaption}
\usepackage{multirow}
\usepackage{algorithm}
\usepackage{algorithmic}
\usepackage[capitalize,noabbrev]{cleveref}
\usepackage{placeins}
\usepackage{enumitem}

\usepackage{tabularx}
\usepackage{array}
\usepackage{ragged2e}

\definecolor{ScopeBlue}{HTML}{F3F7FB}
\definecolor{ScopeGray}{HTML}{F7F7F7}

\newcolumntype{Y}{>{\RaggedRight\arraybackslash}X}

\theoremstyle{plain}
\newtheorem{theorem}{Theorem}[section]
\newtheorem{lemma}[theorem]{Lemma}
\newtheorem{proposition}[theorem]{Proposition}
\newtheorem{corollary}[theorem]{Corollary}
\theoremstyle{definition}
\newtheorem{assumption}[theorem]{Assumption}

\theoremstyle{remark}

\newcommand{\R}{\mathbb{R}}
\newcommand{\E}{\mathbb{E}}
\newcommand{\Prob}{\mathbb{P}}
\newcommand{\1}{\mathbf{1}}
\newcommand{\TopK}{\operatorname{TopK}}

\newcommand{\norm}[1]{\left\lVert #1 \right\rVert}
\newcommand{\abs}[1]{\left\lvert #1 \right\rvert}

\newcommand{\KL}{D_{\mathrm{KL}}}
\newcommand{\ncsp}{\textsc{NCSP}}

\title{When Does Noise Sensitivity Reveal Head-Accessible Shortcuts?}

\author{Rajeev Ranjan Dwivedi, Mohammedkaif Mohammedrafiq Kalagond \& Vinod K.\ Kurmi \\
Indian Institute of Science Education and Research Bhopal (IISERB) \\
\texttt{\{rajeev22, mohammedkaif23, vinodkk\}@iiserb.ac.in}
}

\begin{document}
\maketitle
\lhead{Preprint}

\begin{abstract}
Can mild input noise reveal which coordinates a frozen vision model uses as
shortcuts? We measure the class-conditional change of each pooled
representation coordinate and use this score in Noise-based Class-Conditional
Sensitivity Pruning (\textsc{NCSP}). The method masks sensitive connections in
each row of a linear classifier and refits the unmasked head parameters on clean
labeled data. The score directly measures brittleness; interpreting it as a
shortcut signal additionally requires nuisance-linked coordinates to be
head-accessible, coordinate-aligned, and more probe-sensitive than stable
semantic alternatives. Under sub-exponential tails, empirical top-$k$ masks
nearly minimize retained sensitivity mass; the constrained refit is convex and
norm-controlled; and cross-row conditions yield prediction and KL-stability
bounds. The full pipeline raises BAR accuracy from $60.51\%$ to $89.64\%$,
Waterbirds WGA from $63.74\%$ to $79.43\%$, MetaShift WGA from $69.60\%$ to
$86.05\%$, and FB-CMNIST accuracy at $q=0.99$ from $25.5\%$ to $91.9\%$.
Matched controls qualify these gains: clean-data head refitting accounts for a
large share of the improvement, sensitivity masks do not uniformly beat random
or magnitude-based masks, and a 20-class stress test shows no
sensitivity-specific advantage. \textsc{NCSP} is therefore a conditional audit
and intervention for a particular representation and probe, not a general
guarantee of worst-group performance.
\end{abstract}

\section{Introduction}
\label{sec:introduction}

Modern visual classifiers can achieve high average accuracy while relying on
background, texture, color, or context cues that fail under subpopulation and
context shifts~\citep{lapuschkin2019unmasking,geirhos2020shortcut,wang2020high,beery2018recognition}.
Many methods address this problem by retraining with group annotations,
environments, or inferred hard examples~\citep{sagawa2019distributionally,koh2021wilds,arjovsky2019invariant,krueger2021out,nam2020learning,liu2021just,creager2021environment,sohoni2020no,eyuboglu2022domino}.
We study a narrower deployment setting: the model is already trained, the
backbone will remain frozen, and nuisance labels may be unavailable.

Our question is whether the representation--head interface contains a usable
signal for auditing this model. We measure the class-conditional response of
each pooled representation coordinate to mild input noise. This quantity is a
\emph{brittleness diagnostic}; it identifies a shortcut only when nuisance-linked
coordinates are more probe-sensitive than stable semantic alternatives and are
accessible through the final linear head. We call this condition a
\emph{stability--semantics gap}. It does not require every shortcut to be
high-frequency, and it does not follow from sensitivity alone.

Noise-based Class-Conditional Sensitivity Pruning (\ncsp) uses this score to
mask the most sensitive connections in each class row of a linear head, then
refits the unmasked head parameters on clean labeled data. The row-specific
mask preserves coordinates that may be brittle for one class but useful for
another. The refit is a constrained multiclass logistic-regression problem;
the backbone never changes.

The method is conditional and coordinate-dependent. Controlled comparisons
show that clean-data head refitting explains much of the improvement over ERM,
and sensitivity masks do not uniformly beat random or magnitude-based masks.
Label-only validation can screen out an unsupported intervention, but it cannot
guarantee worst-group model selection. We therefore evaluate both positive and
negative cases and retain the original model when the diagnostic premise is not
supported.

\paragraph{Contributions.}
\begin{enumerate}[leftmargin=*,nosep]
    \item We introduce a class-conditional finite-noise brittleness diagnostic
    for frozen representations and state the additional conditions required to
    interpret it as evidence of a head-accessible shortcut.
    \item We study a row-specific masking and constrained-refit pipeline that
    uses target labels but no nuisance labels during intervention.
    \item We prove finite-sample sensitivity-ranking guarantees under
    sub-exponential tails, convexity and norm control of the refit, and
    row-matched and cross-row stability bounds.
    \item We evaluate the method and matched controls on BAR, Waterbirds,
    MetaShift, FB-CMNIST, and a 20-class NICO++ stress test, reporting where
    sensitivity ranking helps and where it does not.
\end{enumerate}

\section{Related work}
\label{sec:related_work}

\paragraph{Spurious correlations and group robustness.}
Shortcut learning has been documented across natural and synthetic settings, where texture, color, background, or context can dominate decision rules despite being non-causal for the target label~\citep{geirhos2020shortcut,wang2020high,ye2024spurious}. Group-robust objectives directly optimize worst-case subpopulation performance when group labels are available~\citep{sagawa2019distributionally,koh2021wilds}. Invariant methods such as IRM and REx seek predictors that remain stable across environments~\citep{arjovsky2019invariant,krueger2021out}. \ncsp\ targets a complementary setting: a biased model is already trained, group labels are not used for debiasing or model selection, and only the final linear head is modified.

\paragraph{Label-free bias discovery.}
Learning from Failure (LfF)~\citep{nam2020learning}, Just Train Twice
(JTT)~\citep{liu2021just}, Environment Inference for Invariant Learning
(EIIL)~\citep{creager2021environment}, No Subclass Left Behind
(NSLB)~\citep{sohoni2020no}, Domino~\citep{eyuboglu2022domino},
Spotlight~\citep{deon2022spotlight}, Frustratingly Easy Environment
Discovery (FEED)~\citep{zare2024feed}, Cross-Risk Minimization
(XRM)~\citep{pezeshki2024xrm}, and anomaly-detection-based debiasing
approaches~\citep{pastore2025anomaly} reduce dependence on group
annotations by constructing proxy groups, hard examples, hidden slices,
environments, or anomalous subpopulations from training dynamics, losses,
representations, or model errors. Recent concept- and vision-language-based
approaches instead expose spurious attributes using external semantic
information~\citep{zhang2024amend,dammu2023detecting}. These methods operate
primarily at the sample, environment, slice, or concept level and often require
retraining or an auxiliary discovery stage. \ncsp\ instead audits a trained
representation at the coordinate level and modifies only class-specific
linear-head connections.

\paragraph{Feature-level and last-layer interventions.}
Feature-level debiasing modifies representations, activations, or classifier heads to reduce shortcut reliance. Learning not to Learn and ReBias use biased representations or adversarial objectives~\citep{kim2019learning,bahng2020learning}; SiFER suppresses easily learned features~\citep{shah2020pitfalls,sifer}; and DFR shows that last-layer retraining can be highly effective when group-balanced validation data are available~\citep{kirichenko2023last}. Recent activation-erasing and representation-regularization methods also intervene after representation learning~\citep{he2025eva,pmlr-v258-wen25a}. \ncsp\ is closest to last-layer methods, but its mask is discovered from perturbation sensitivity and its refit uses only label-supervised clean data.

\paragraph{Noise sensitivity, non-robust features, and pruning.}
Perturbations are widely used for adversarial training, corruption robustness, augmentation, and certification~\citep{madry2017towards,hendrycks2019benchmarking,hendrycks2020augmix,cohen2019certified}. Related work shows that standard models use non-robust yet predictive features~\citep{ilyas2019adversarial}, and that high-frequency or surface-statistical cues can shape generalization~\citep{jo2017measuring,yin2019fourier,wang2020high}. \ncsp\ uses perturbations in the reverse direction, to diagnose unstable representation coordinates rather than to train global robustness. This distinguishes it from compression pruning~\citep{lecun1989optimal,han2016deep,frankle2019lottery}, which can amplify bias when shortcut features acquire large weights~\citep{hooker2020characterising}.

\section{Problem setup and method}
\label{sec:method}

\subsection{Setup}
\label{subsec:setup}
Let $(X,Y,Z)\sim P_{\mathrm{tr}}$, where $X\in\mathcal{X}$ is an input, $Y\in\{1,\ldots,C\}$ is the target label, and $Z$ is a nuisance attribute. Spurious correlation means that $P_{\mathrm{tr}}(Z\mid Y)$ is skewed, while robust prediction should remain accurate under shifts in $P(Z\mid Y)$ that preserve the semantics of $Y$. \ncsp\ does not use $Z$ during sensitivity estimation, pruning, refitting, or model selection; when group labels are available, they are used only for evaluation.

We assume a trained feature extractor $\phi:\mathcal{X}\to\R^d$ and a linear head $W\in\R^{C\times d}$. The class-$c$ logit is
\begin{equation}
    z_c(x)=\langle W_c,\phi(x)\rangle,
    \label{eq:logit}
\end{equation}
where $W_c$ is the $c$-th row of $W$. The goal is to reduce reliance on nuisance-linked coordinates of $\phi(x)$ while preserving enough label-semantic coordinates for accurate classification.

\subsection{Class-conditional noise sensitivity}
\label{subsec:sensitivity}
For a Gaussian probe $T_\sigma(x)=x+\varepsilon$, $\varepsilon\sim\mathcal{N}(0,\sigma^2 I)$, define the population class-conditional sensitivity of coordinate $j$ as
\begin{equation}
    S_{c,j}=\E\!\left[\abs{\phi_j(T_\sigma(X))-\phi_j(X)}\mid Y=c\right].
    \label{eq:population_sensitivity}
\end{equation}
Given $N_e$ examples $\mathcal{S}_c=\{x_i:y_i=c\}$, \ncsp\ estimates
\begin{equation}
    d_{c,j}=\frac{1}{\abs{\mathcal{S}_c}}\sum_{x\in\mathcal{S}_c}\abs{\phi_j(T_\sigma(x))-\phi_j(x)}.
    \label{eq:empirical_sensitivity}
\end{equation}
The probe is a local stress test and does not attempt to reproduce the test distribution. Coordinates that respond strongly to a mild label-preserving perturbation are treated as candidates for shortcut-linked brittleness.

\subsection{Sensitivity pruning and constrained head refit}
\label{subsec:pruning_refit}
For pruning ratio $\tau\in(0,1)$ and $k=\lceil \tau d\rceil$, \ncsp\ forms a class-specific index set
\begin{equation}
    P_c=\TopK(d_c,k),
    \label{eq:topk}
\end{equation}
where $\TopK(d_c,k)$ returns the indices of the $k$ largest entries of $d_c$. It then constrains $W_{c,j}=0$ for all $j\in P_c$ and re-optimizes the remaining head parameters:
\begin{equation}
\begin{aligned}
    \min_{W\in\R^{C\times d}}\quad
    &\frac{1}{n}\sum_{i=1}^n \ell_{\mathrm{ce}}(W\phi(x_i),y_i)+\frac{\lambda}{2}\norm{W}_F^2\\
    \text{s.t.}\quad
    &W_{c,j}=0\qquad \forall c\in[C],\; j\in P_c .
\end{aligned}
\label{eq:constrained_refit}
\end{equation}
Class conditioning matters because the same coordinate may be brittle for one class but useful for another, especially when different labels co-occur with different contexts. Row-specific masks therefore avoid the overly blunt intervention of globally deleting the same feature dimensions for all classes.
We sort by decreasing sensitivity and use coordinate index as a deterministic
secondary key. Tie-breaking makes the implementation reproducible but does not
supply a sensitivity gap or a nuisance-recovery guarantee.

\begin{algorithm}[h]
\caption{Noise-based Class-Conditional Sensitivity Pruning (\ncsp)}
\label{alg:ncsp}
\begin{algorithmic}[1]
\STATE \textbf{Input:} trained feature extractor $\phi$, linear head $W$, normalized labeled data $\mathcal{D}$, noise scale $\sigma$, pruning ratio $\tau$, sensitivity budget $N_e$.
\STATE Freeze $\phi$ and set $k=\lceil \tau d\rceil$.
\FOR{$c=1$ to $C$}
    \STATE Sample $\mathcal{S}_c\subset\{x_i:y_i=c\}$ with $\abs{\mathcal{S}_c}=N_e$.
    \STATE Draw an independent $\varepsilon\sim\mathcal N(0,\sigma^2I)$ for each $x$ and set $T_\sigma(x)=x+\varepsilon$ before the frozen backbone.
    \STATE Compute $d_{c,j}=\frac{1}{\abs{\mathcal{S}_c}}\sum_{x\in\mathcal{S}_c}\abs{\phi_j(T_\sigma(x))-\phi_j(x)}$ for all $j\in[d]$.
    \STATE Set $P_c=\TopK(d_c,k)$ using coordinate index to break ties, and form $M_{c,j}=0$ for $j\in P_c$, $M_{c,j}=1$ otherwise.
\ENDFOR
\STATE Refit the head on clean labeled data by solving Eq.~\eqref{eq:constrained_refit}, enforcing $W\leftarrow W\odot M$ after each optimizer step.
\STATE \textbf{Return:} frozen $\phi$ and masked/refit head $W\odot M$.
\end{algorithmic}
\end{algorithm}

\section{Theory and diagnostic evidence}
\label{sec:theory_diagnostics}

\ncsp\ should be read as a conditional diagnostic and intervention. The formal assumption does not require every shortcut to be high-frequency. It requires that, for the trained representation and the probe under consideration, nuisance-predictive coordinates occupy a row-wise, head-accessible coordinate support whose perturbation sensitivity is larger than that of the stable semantic alternatives. Frequency can be one mechanism that produces this gap in texture- or background-biased datasets, but it is not required by the method.

The central object is the finite-noise sensitivity in Eq.~\eqref{eq:population_sensitivity}. We therefore treat $S_{c,j}$ as the primary estimand and use gradient quantities only as interpretation. This avoids making the theory depend on global smoothness of the backbone and is better aligned with ReLU networks.

\begin{lemma}[Finite-noise sensitivity for locally Lipschitz features]
\label{lem:gaussian_sensitivity}
Let $\phi_j:\R^n\to\R$ be locally Lipschitz, let $G\sim\mathcal{N}(0,I_n)$, and define
\[
    S_j(x;\sigma)
    =
    \E_G\left[\abs{\phi_j(x+\sigma G)-\phi_j(x)}\right].
\]
For any $x$ at which $\nabla \phi_j(x)$ exists and the expectations below are finite,
\begin{equation}
    S_j(x;\sigma)
    =
    \sigma
    \E_G
    \left[
    \left|
    \int_0^1
    \nabla\phi_j(x+t\sigma G)^\top G\,dt
    \right|
    \right],
    \label{eq:path_sensitivity}
\end{equation}
where the gradient exists almost everywhere along the segment. If
\[
    \eta_j(x,\sigma)
    =
    \E_G
    \int_0^1
    \norm{\nabla\phi_j(x+t\sigma G)-\nabla\phi_j(x)}_2
    \norm{G}_2\,dt
    <\infty ,
\]
then
\begin{equation}
\left|
S_j(x;\sigma)
-
\sqrt{\frac{2}{\pi}}\sigma\norm{\nabla\phi_j(x)}_2
\right|
\le
\sigma\eta_j(x,\sigma).
\label{eq:lipschitz_gradient_bound}
\end{equation}
\end{lemma}

For smooth features with a Hessian bound, Eq.~\eqref{eq:lipschitz_gradient_bound} recovers the usual $O(n\sigma^2)$ Taylor remainder. For piecewise-affine ReLU networks, the relation is exact inside a fixed activation region, and the only error comes from activation-boundary crossings. Thus the implementation estimates the finite-$\sigma$ perturbation modulus directly; the local-gradient view is an explanatory corollary, not the definition of the method.

\begin{assumption}[Axis-aligned head-accessible sensitivity gap]
\label{ass:sensitivity_gap}
For each class $c$, let $B_c\subseteq[d]$ denote the row-wise nuisance-linked coordinate support: coordinates through which row $c$ of the linear head can directly use the nuisance factor. The nuisance support is axis-aligned and head-accessible if pruning $W_{c,j}$ for $j\in B_c$ removes the direct nuisance contribution to logit $c$. We say there is a class-conditional sensitivity gap at budget $k$ if
\[
    \min_{j\in B_c} S_{c,j}
    >
    \max_{j\notin B_c} S_{c,j}
    +
    \gamma_c
    \qquad\text{for some }\gamma_c>0,
\]
with $k\ge |B_c|$. This assumption is used only for nuisance-support recovery. The stability bounds below still hold as near-optimal retained-sensitivity guarantees even when exact nuisance recovery is not available.
\end{assumption}

Let $\widehat P_c=\TopK(d_c,k)$ be the empirical \ncsp\ mask and let  $ P_c^\star(k)=\TopK(S_c,k)$ be the population top-$k$ sensitivity mask. Define the retained sensitivity mass
\[
    R_c(P)=\sum_{j\notin P}S_{c,j}.
\]

\begin{proposition}[Finite-sample sensitivity-mask recovery and near-optimality]
\label{prop:finite_sample}
Assume that, for all $c\in[C]$ and $j\in[d]$, the centered variables
\[
    U_{c,j}-S_{c,j},
    \qquad
    U_{c,j}=\abs{\phi_j(T_\sigma(X))-\phi_j(X)},
    \qquad\text{conditional on }Y=c,
\]
are sub-exponential with parameters $(\nu,b)$ uniformly over $c,j$.
Then there is a universal constant $K>0$ such that, with probability at
least $1-\delta$,
\begin{equation}
    \max_{c\in[C],j\in[d]}
    \abs{d_{c,j}-S_{c,j}}
    \le
    \epsilon_N
    :=
    K\max\left\{
    \nu\sqrt{\frac{\log(2Cd/\delta)}{N_e}},
    b\frac{\log(2Cd/\delta)}{N_e}
    \right\} .
    \label{eq:uniform_subexponential}
\end{equation}
On this event, the following hold for every class $c$:
\begin{enumerate}[leftmargin=*]
    \item If the population top-$k$ gap
    \[
        \gamma_c(k)=S_{c,(k)}-S_{c,(k+1)}
    \]
    satisfies $\gamma_c(k)>2\epsilon_N$, then $\widehat P_c=P_c^\star(k)$.
    \item Even without any gap,
    \begin{equation}
        R_c(\widehat P_c)
        \le
        \min_{\abs{P}=k}R_c(P)+2k\epsilon_N .
        \label{eq:near_opt_retained_sensitivity}
    \end{equation}
    Thus empirical top-$k$ pruning is near-optimal for removing population sensitivity mass.
    \item Under Assumption~\ref{ass:sensitivity_gap}, if $\gamma_c>2\epsilon_N$ and $k\ge |B_c|$, then $B_c\subseteq \widehat P_c$.
\end{enumerate}
\end{proposition}

\begin{proposition}[Convexity and norm control of the constrained refit]
\label{prop:convexity}
For fixed $\phi$ and fixed masks $\{\widehat P_c\}_{c=1}^C$, Eq.~\eqref{eq:constrained_refit} is convex in the free entries of $W$. If $\lambda>0$, it is strongly convex on the free-coordinate subspace. Moreover, if $\widehat W$ is its optimizer, then
\begin{equation}
    \norm{\widehat W}_F
    \le
    R_\lambda
    :=
    \sqrt{\frac{2\log C}{\lambda}} .
    \label{eq:refit_norm_bound}
\end{equation}
\end{proposition}

\begin{proposition}[Post-refit logit-stability bound]
\label{prop:logit_stability}
Let $\widehat W$ be the masked/refit head returned by Eq.~\eqref{eq:constrained_refit}, and let
\[
    \widehat z_c(x)=\langle \widehat W_c,\phi(x)\rangle .
\]
Then, for every class $c$,
\begin{equation}
\begin{aligned}
    \E\!\left[
    \abs{\widehat z_c(T_\sigma(X))-\widehat z_c(X)}
    \mid Y=c
    \right]
    &\le
    R_\lambda R_c(\widehat P_c).
\end{aligned}
\label{eq:post_refit_logit_bound}
\end{equation}
Combining this with Proposition~\ref{prop:finite_sample}, with probability at least $1-\delta$,
\begin{equation}
    \E\!\left[
    \abs{\widehat z_c(T_\sigma(X))-\widehat z_c(X)}
    \mid Y=c
    \right]
    \le
    R_\lambda
    \left(
    \min_{\abs{P}=k}R_c(P)+2k\epsilon_N
    \right).
    \label{eq:post_refit_near_optimal_bound}
\end{equation}
Thus the \ncsp\ pipeline, including refitting, has a finite-sample near-optimal stability bound for the retained sensitivity surrogate it optimizes.
\end{proposition}

Proposition~\ref{prop:logit_stability} is row-matched: it controls logit row
$c$ on examples with $Y=c$. Appendix~\ref{app:prediction_kl_proof} gives
multiclass prediction and KL statements under cross-row sensitivities and
second moments, while
Appendix~\ref{app:causal_view} gives a conditional nuisance-shift invariance
result under an additional two-subspace support assumption. These results are
conditional. They support group-shift robustness only when the
selected row masks cover the head-accessible nuisance support and stable semantic
coordinates remain available.

\begin{figure}[t]
  \centering
  \begin{subfigure}[t]{0.48\textwidth}
    \centering
    \includegraphics[width=\linewidth]{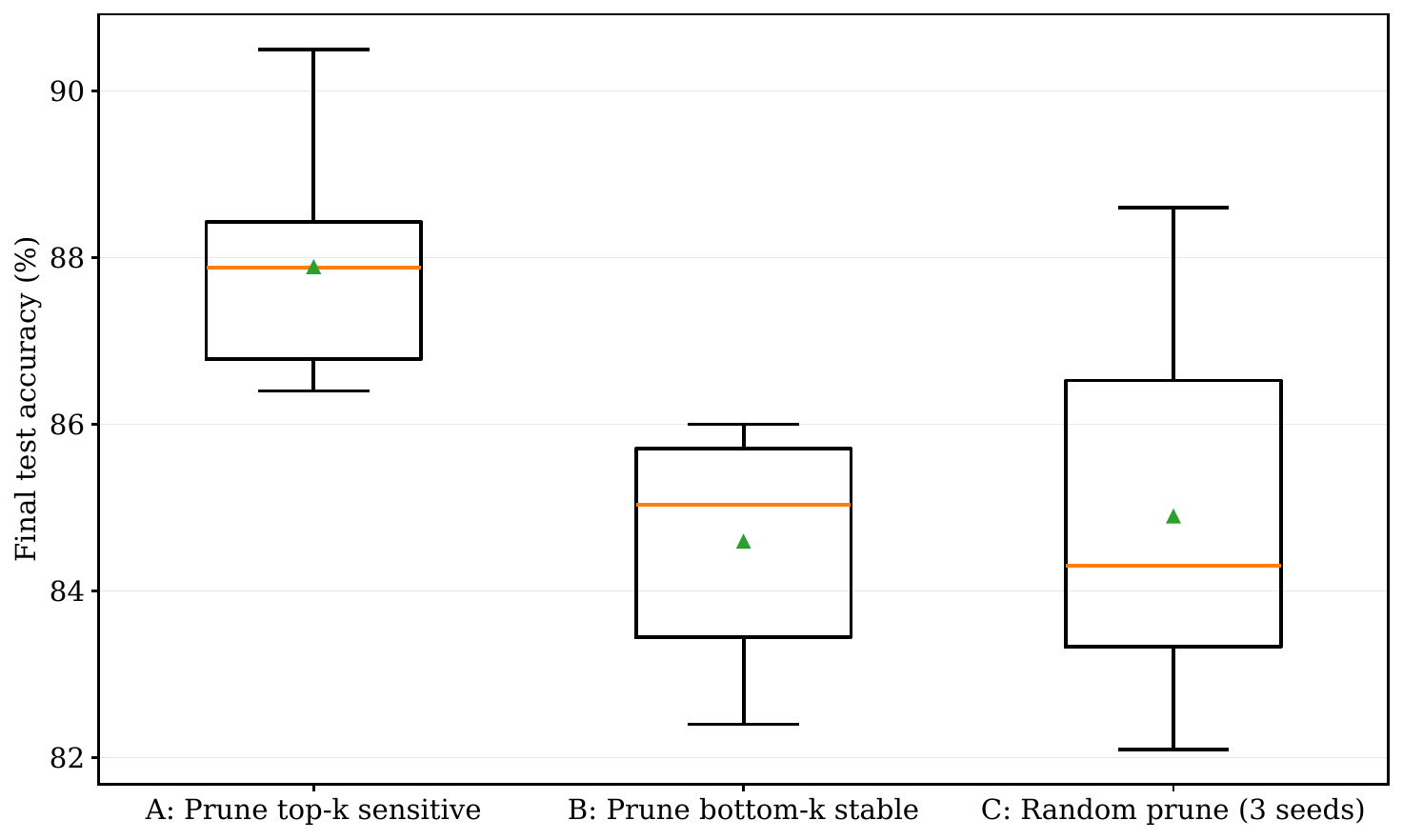}
    \caption{Reverse pruning.}
    \label{fig:reverse_pruning}
  \end{subfigure}
  \hfill
  \begin{subfigure}[t]{0.48\textwidth}
    \centering
    \includegraphics[width=\linewidth]{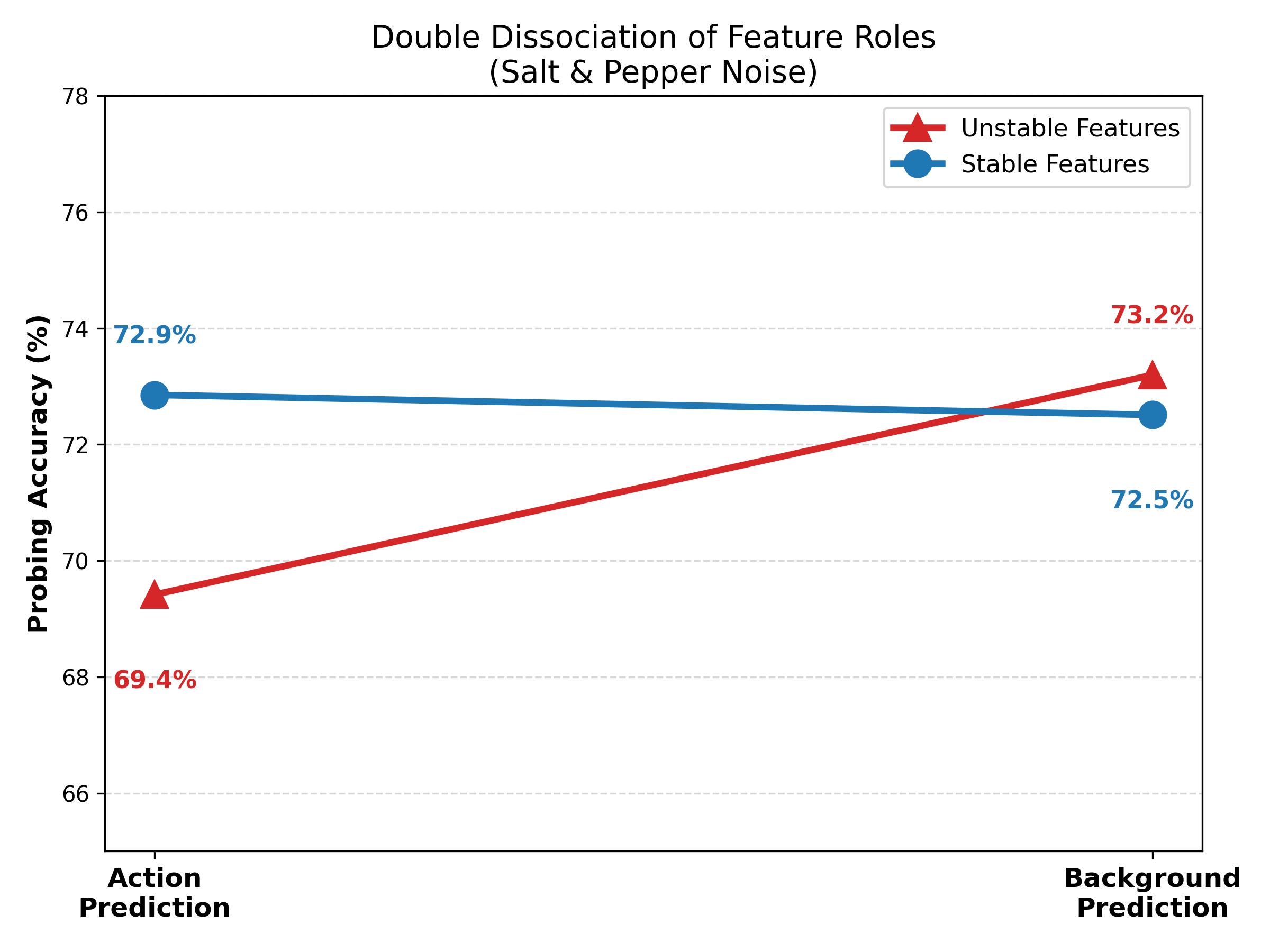}
    \caption{Probe dissociation.}
    \label{fig:double_dissociation}
  \end{subfigure}
    \caption{\textbf{Sanity checks for the stability--semantics gap.} Left: pruning the most noise-sensitive coordinates preserves clean accuracy better than pruning the least-sensitive coordinates, suggesting that high-sensitivity coordinates are comparatively removable. Right: linear probes trained on sensitive coordinates decode the nuisance/background attribute more strongly than the label, while stable coordinates show the opposite trend.}
  \label{fig:stability_semantics_gap}
\end{figure}

\paragraph{Diagnostic sanity checks.}
The theory predicts that high-sensitivity coordinates should be useful pruning targets only when they are both removable and nuisance-informative. Figure~\ref{fig:stability_semantics_gap} tests these implications. Reverse pruning checks the retained-sensitivity premise: removing top-sensitive coordinates preserves clean accuracy better than removing bottom-sensitive coordinates, suggesting that the high-sensitivity subset is comparatively removable. Nuisance-probe dissociation checks the nuisance-alignment premise: the sensitive subset carries structured signal more aligned with the confounder than with the label. These checks do not replace group-shift evaluation. They help decide whether the sensitivity-gap and head-accessibility assumptions are plausible on a given model and dataset.

\section{Experiments}
\label{sec:experiments}

\paragraph{Datasets.}
We evaluate on four spurious-correlation benchmarks. BAR is an action-recognition benchmark where action labels co-occur with typical backgrounds during training, but the test set removes the biased background context~\citep{nam2020learning}. Waterbirds is a composite benchmark where bird type is spuriously correlated with water or land background~\citep{sagawa2019distributionally}. MetaShift constructs natural context shifts from Visual Genome co-occurrences, and we use a cat/dog indoor/outdoor setup with group evaluation~\citep{liang2022metashift,krishna2017visual}. FB-CMNIST is a controlled color-bias benchmark with foreground/background color shortcuts and training bias ratio $q$~\citep{sarridis2024badd}. Dataset sizes, group distributions, and construction details are in Appendix~\ref{app:datasets}.

\paragraph{Protocol.}
All main experiments use a ResNet-18 backbone initialized with ImageNet weights~\citep{he2016deep} and a linear classification head. We first train the model with standard ERM, then freeze the backbone and apply \ncsp\ post hoc. Sensitivities are estimated from $N_e$ samples per class; masks are class-conditional; only the linear head is refit. Noise is injected after standard input normalization and before the frozen backbone. We fix $\tau=0.25$ and $\sigma=0.2$ across the natural-image benchmarks and use $\sigma=0.1$ on FB-CMNIST. Checkpoints use label-only validation accuracy; group labels are used only for final reporting. This protocol avoids tuning on test-group metrics but does not guarantee worst-group model selection.

\paragraph{Metrics.}
For BAR, the standard test split removes the biased background context, so we report average accuracy. For Waterbirds and MetaShift, we report both average accuracy and worst-group accuracy (WGA), where the worst group corresponds to bias-conflicting subpopulations such as waterbirds on land. For FB-CMNIST, we report accuracy on an unbiased balanced test set under increasing training bias ratio $q$.

\begin{table}[t]
\centering
\small
\caption{\textbf{Main results on real-world spurious-correlation benchmarks.} Mean $\pm$ standard deviation over three runs where available. \ncsp\ is a group-label-free post-hoc method. It achieves strong average accuracy and improves WGA over ERM, but it does not dominate methods optimized directly for Waterbirds WGA.}
\label{tab:main_results}
\setlength{\tabcolsep}{3.8pt}
\resizebox{0.8\linewidth}{!}{%
\begin{tabular}{l c cc cc}
\toprule
\multirow{2}{*}{Method} & BAR & \multicolumn{2}{c}{Waterbirds} & \multicolumn{2}{c}{MetaShift} \\
\cmidrule(lr){2-2}\cmidrule(lr){3-4}\cmidrule(lr){5-6}
& Avg. & Avg. & Worst & Avg. & Worst \\
\midrule
ERM & $60.51{\pm}4.3$ & $90.10{\pm}6.2$ & $63.74{\pm}3.2$ & $83.30{\pm}0.3$ & $69.60{\pm}0.4$ \\
LfF~\citep{nam2020learning} & $62.98{\pm}2.8$ & $89.60{\pm}2.4$ & $74.98{\pm}2.1$ & $80.20{\pm}0.3$ & $73.10{\pm}1.6$ \\
EIIL~\citep{creager2021environment} & $68.44{\pm}1.2$ & $95.88{\pm}1.7$ & $77.20{\pm}1.0$ & -- & -- \\
JTT~\citep{liu2021just} & $68.53{\pm}3.2$ & $93.70{\pm}0.5$ & $84.98{\pm}0.5$ & $90.29{\pm}0.5$ & $82.61{\pm}0.4$ \\
DFR~\citep{kirichenko2023last} & $74.12{\pm}1.1$ & $91.70{\pm}0.7$ & $83.40{\pm}1.4$ & $87.86{\pm}0.1$ & $79.07{\pm}0.1$ \\
SiFER~\citep{sifer} & $72.08{\pm}0.4$ & $96.11{\pm}0.6$ & $77.22{\pm}0.4$ & -- & -- \\
DEDIER~\citep{Tiwari_2024_WACV} & $72.44{\pm}0.6$ & $92.20{\pm}0.6$ & $89.80{\pm}0.5$ & $87.25{\pm}1.0$ & $77.82{\pm}0.9$ \\
PDE~\citep{deng2023robust} & $72.55{\pm}0.4$ & $92.10{\pm}0.4$ & $\mathbf{90.80{\pm}0.2}$ & $89.12{\pm}0.3$ & $81.25{\pm}0.2$ \\
ERM+ElRep~\citep{pmlr-v258-wen25a} & $79.80{\pm}0.7$ & $95.50{\pm}0.2$ & $60.51{\pm}1.6$ & $85.91{\pm}0.6$ & $72.14{\pm}2.5$ \\
EvA-E~\citep{he2025eva} & $73.70{\pm}0.8$ & $95.71{\pm}1.3$ & $81.31{\pm}1.5$ & $81.06{\pm}4.9$ & $73.11{\pm}5.8$ \\
EvA-C~\citep{he2025eva} & $86.22{\pm}1.1$ & $91.15{\pm}1.3$ & $80.01{\pm}1.9$ & $87.28{\pm}3.6$ & $81.40{\pm}3.4$ \\
\textbf{\ncsp\ (ours)} & $\mathbf{89.64{\pm}1.02}$ & $\mathbf{97.11{\pm}0.29}$ & $79.43{\pm}1.11$ & $\mathbf{92.49{\pm}0.8}$ & $\mathbf{86.05{\pm}1.2}$ \\
\bottomrule
\end{tabular}}
\end{table}

\begin{table}[t]
\centering
\small
\caption{\textbf{Unbiased test accuracy on FB-CMNIST under increasing bias.} ERM collapses as $q\to1$, while \ncsp\ keeps $91.9\%$ accuracy at $q=0.99$.}
\label{tab:results_cmnist}
\setlength{\tabcolsep}{8pt}
\scalebox{0.8}{
\begin{tabular}{lccc}
\toprule
Method & $q=0.90$ & $q=0.95$ & $q=0.99$ \\
\midrule
ERM & 82.5 & 57.9 & 25.5 \\
BC-BB~\citep{hong2021bb} & 80.9 & 66.0 & 40.9 \\
EnD~\citep{tartaglione2021end} & 82.5 & 57.5 & 25.7 \\
FLAC~\citep{sarridis2023flac} & 84.4 & 63.1 & 32.4 \\
FairKL~\citep{barbano2022fairkl} & 87.6 & 61.6 & 42.0 \\
BAdd~\citep{sarridis2024badd} & \textbf{95.6} & 89.0 & 69.5 \\
\textbf{\ncsp\ (ours)} & 94.1 & \textbf{92.4} & \textbf{91.9} \\
\bottomrule
\end{tabular}}
\end{table}

\subsection{Main results}
\label{subsec:main_results}

Table~\ref{tab:main_results} shows that the full \ncsp\ pipeline improves the ERM baseline on the four main benchmarks. On BAR, it reaches $89.64\%$ average accuracy, $29.1$ points above ERM and $3.4$ points above the strongest listed baseline, EvA-C. The matched controls in Appendix~\ref{app:additional_controls} show, however, that clean-data head refitting explains much of this gain and that sensitivity ranking does not uniformly outperform random or magnitude-based masks.

On Waterbirds, \ncsp\ achieves the best average accuracy in the table ($97.11\%$) and improves WGA over ERM by $+15.7$ points. However, it does not maximize WGA: JTT, DEDIER, and PDE achieve stronger worst-group performance. We therefore interpret Waterbirds as a trade-off result rather than a dominance result. \ncsp\ occupies a high-average-accuracy, low-compute, group-label-free point on the Pareto frontier; methods that explicitly optimize hard examples or worst groups can be preferable when the only objective is Waterbirds WGA.

On MetaShift, \ncsp\ reaches $92.49\%$ average accuracy and $86.05\%$ WGA. On FB-CMNIST, ERM drops from $82.5\%$ to $25.5\%$ as the training bias increases from $q=0.90$ to $q=0.99$, whereas \ncsp\ reaches $91.9\%$ at $q=0.99$. These are results for the complete mask--refit pipeline, not evidence that sensitivity ranking is always the source of the improvement.

\subsection{Ablations and diagnostic behavior}
\label{subsec:ablations}

\begin{figure}[t]
    \centering
    \includegraphics[width=0.85\linewidth]{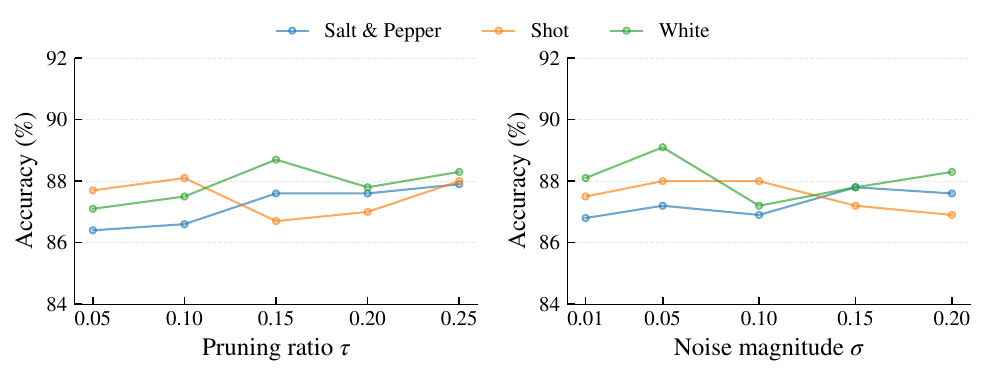}
    \caption{\textbf{Probe and hyperparameter behavior.} Accuracy as a function of pruning ratio $\tau$ and noise magnitude $\sigma$, averaged over the complementary axis. The averaging obscures the high-pruning regime; Appendix~\ref{app:additional_controls} reports the unaggregated pruning sweep.}
    \label{fig:ablation_grid}
\end{figure}

\paragraph{Probe choice and operating range.}
Although the main method uses Gaussian noise, Figure~\ref{fig:ablation_grid} shows related trends for shot and salt-and-pepper probes. This is evidence of limited portability, not probe invariance. We use $\tau=0.25$ as a fixed operating point rather than a universal optimum. The unaggregated sweep in Appendix~\ref{app:additional_controls} shows stable behavior in a moderate range and clear degradation under aggressive pruning.

\begin{figure}[t]
    \centering
    \begin{subfigure}[t]{0.48\linewidth}
        \centering
        \includegraphics[width=\linewidth]{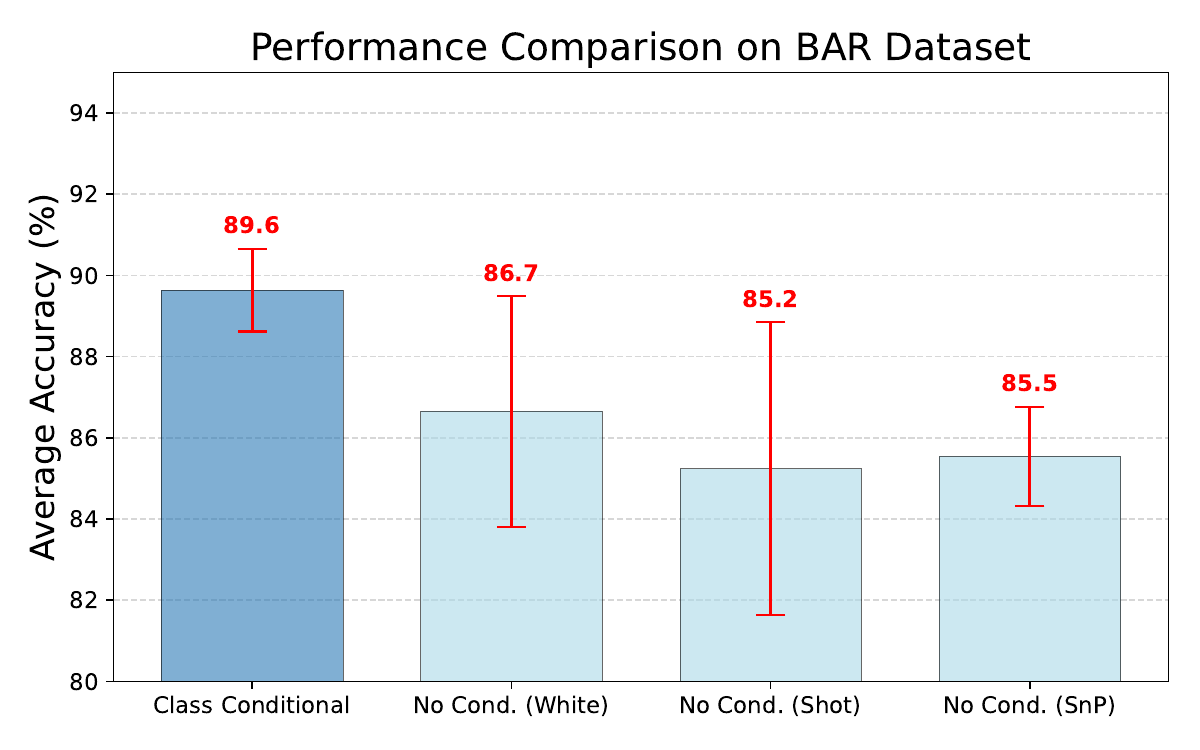}
        \caption{Class-conditional masks.}
        \label{fig:class_conditioning}
    \end{subfigure}
    \hfill
    \begin{subfigure}[t]{0.48\linewidth}
        \centering
        \includegraphics[width=\linewidth]{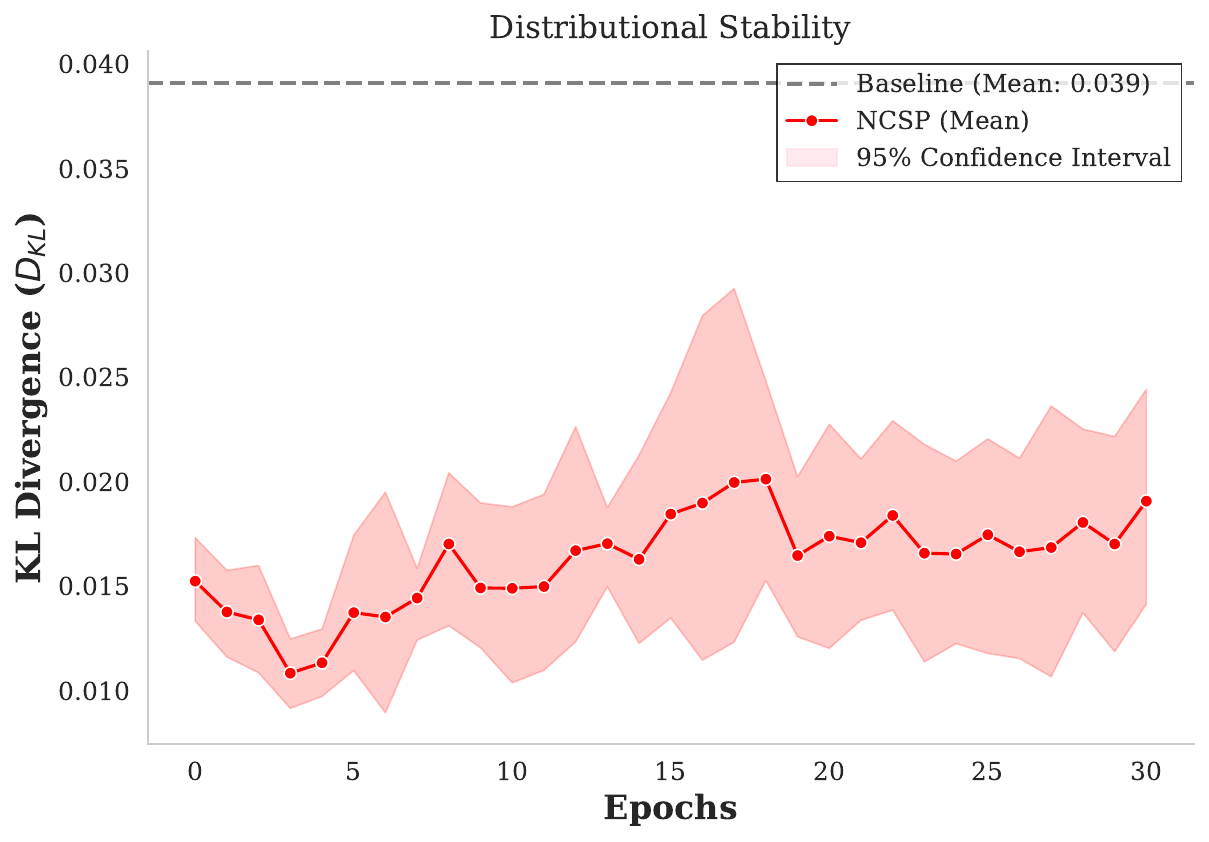}
        \caption{Predictive stability.}
        \label{fig:kl_stability}
    \end{subfigure}
    \caption{\textbf{Mechanistic ablations.} (a) On BAR, class-conditional masks outperform global masks that remove the same coordinates for all classes. (b) During head refit, \ncsp\ keeps the KL divergence between predictions on clean and perturbed inputs below the unpruned baseline, consistent with the logit-instability bound.}
    \label{fig:mechanistic_ablations}
\end{figure}

\paragraph{Why class conditioning matters.}
Figure~\ref{fig:class_conditioning} compares the proposed class-conditional mask with global masks. On BAR, class-conditional pruning obtains $89.6\%$ accuracy, whereas global masks reach $86.7\%$, $85.2\%$, and $85.5\%$ under white, shot, and salt-and-pepper probes. We expect this gap because BAR classes are associated with different background contexts, so a coordinate can be nuisance-linked for one action but useful for another. Per-row masks allow \ncsp\ to suppress class-specific instabilities while preserving shared stable coordinates.

\paragraph{Prediction stability.}
Figure~\ref{fig:kl_stability} measures $\KL(p(\cdot\mid x)\Vert p(\cdot\mid T_\sigma(x)))$ during the constrained refit. The pruned/refit head remains below the unpruned baseline level, indicating that the intervention reduces predictive distribution drift under the same probe used for sensitivity estimation. The KL is a diagnostic rather than a training loss, and it follows
Proposition~\ref{prop:logit_stability} and
Appendix~\ref{app:prediction_kl_proof}: sensitivity pruning reduces retained coordinate perturbation mass, the $\ell_2$-regularized refit controls the norm
of the remaining head, and softmax KL is bounded by squared logit drift.

\section{Scope, limitations, and conclusion}
\label{sec:limitations_conclusion}

\ncsp\ applies only when nuisance-linked coordinates are probe-sensitive,
head-accessible, sufficiently axis-aligned, and separated from stable semantic
alternatives. It is also coordinate- and probe-dependent. Orthogonal rotations
that preserve the original predictor change the post-intervention result, and a
stable nuisance cue can evade the diagnostic entirely.

Reverse pruning, matched random masks, probe agreement, and clean/noisy drift
can reject an unsupported intervention; they cannot certify nuisance invariance
or worst-group accuracy. Label-only validation can also prefer a high-average,
low-WGA model when latent groups are skewed. When group labels or shifted
validation data are available, model selection should use them. When they are
not, the safe output of the audit may be the original model.

The evidence supports \ncsp\ as a low-cost conditional audit and intervention
for frozen visual representations. It does not support sensitivity ranking as
a universal substitute for head refitting, group-aware evaluation, or
representation retraining.

\clearpage
\subsubsection*{AI use statement}
We used AI tools to polish the writing, help draft sections, find spelling
mistakes, and fix formatting. All numerical results come from the authors'
experiments. The authors checked all text and take full responsibility for the
content of this paper.

\subsubsection*{Ethics statement}
This work studies failures caused by spurious visual correlations. Improved
average or worst-group accuracy on the reported benchmarks is not a fairness or
safety certificate. Deployment in medical, biometric, or other high-stakes
settings requires representative subgroup evaluation, confidence intervals,
error analysis, monitoring for new failure slices, and direct optimization of
the required group objective when suitable annotations are available.

\subsubsection*{Reproducibility statement}
Algorithm~\ref{alg:ncsp} specifies the intervention. Appendix~\ref{app:algorithmic_details}
gives tensor shapes, mask enforcement, variants, and complexity;
Appendix~\ref{app:datasets} gives dataset and evaluation details;
Appendix~\ref{app:hyperparameters} reports optimization settings; and
Appendix~\ref{app:proofs} contains the complete proofs. Main results report
multi-run statistics where available, while single-run and preliminary stress
tests are labeled explicitly.

\bibliographystyle{iclr2027_conference}
\bibliography{main}

\clearpage
\appendix
\setcounter{table}{0}
\setcounter{figure}{0}
\numberwithin{table}{section}
\numberwithin{figure}{section}
\renewcommand{\thetable}{\Alph{section}.\arabic{table}}
\renewcommand{\thefigure}{\Alph{section}.\arabic{figure}}

\section{Full theory and proofs}
\label{app:proofs}

This appendix gives the formal details behind the theory statements in Section~\ref{sec:theory_diagnostics}. The results give a conditional account of \textsc{NCSP}. The method always estimates class-conditional finite-noise sensitivity. When nuisance-linked coordinates are head-accessible, approximately axis-aligned, and more sensitive to the chosen perturbation probe than stable semantic alternatives, the resulting masks can remove direct shortcut reliance from the final head. The theory does not claim that all spurious features are high-frequency, nor that all semantic features are stable.

\subsection{Finite-noise sensitivity for nonsmooth networks}
\label{app:gaussian_proof}

\begin{proof}[Proof of Lemma~\ref{lem:gaussian_sensitivity}]
Let $G\sim\mathcal{N}(0,I_n)$ and fix $x$. Because $\phi_j$ is locally Lipschitz, Rademacher's theorem implies that it is differentiable almost everywhere. For almost every Gaussian direction $G$, the one-dimensional function
\[
    h_G(t)=\phi_j(x+t\sigma G),\qquad t\in[0,1],
\]
is absolutely continuous, and therefore
\[
    \phi_j(x+\sigma G)-\phi_j(x)
    =
    h_G(1)-h_G(0)
    =
    \sigma
    \int_0^1
    \nabla\phi_j(x+t\sigma G)^\top G\,dt .
\]
Taking absolute values and expectation gives Eq.~\eqref{eq:path_sensitivity}. At a point $x$ where $\nabla\phi_j(x)$ exists, write
\[
    \sigma
    \int_0^1
    \nabla\phi_j(x+t\sigma G)^\top G\,dt
    =
    \sigma\nabla\phi_j(x)^\top G
    +
    \sigma
    \int_0^1
    \bigl(\nabla\phi_j(x+t\sigma G)-\nabla\phi_j(x)\bigr)^\top G\,dt .
\]
Using $\bigl|\abs{a+b}-\abs{a}\bigr|\le \abs{b}$ and Cauchy--Schwarz,
\[
\begin{aligned}
&\left|
S_j(x;\sigma)
-
\E_G\abs{\sigma\nabla\phi_j(x)^\top G}
\right|  \\
&\qquad\le
\sigma
\E_G
\int_0^1
\norm{\nabla\phi_j(x+t\sigma G)-\nabla\phi_j(x)}_2
\norm{G}_2\,dt
=
\sigma\eta_j(x,\sigma).
\end{aligned}
\]
Since $\nabla\phi_j(x)^\top G$ is a centered Gaussian with variance $\norm{\nabla\phi_j(x)}_2^2$,
\[
    \E_G\abs{\sigma\nabla\phi_j(x)^\top G}
    =
    \sqrt{\frac{2}{\pi}}\sigma\norm{\nabla\phi_j(x)}_2 .
\]
Combining the last two displays proves Eq.~\eqref{eq:lipschitz_gradient_bound}.
\end{proof}

\paragraph{Smooth special case.}
If $\phi_j$ is twice differentiable and $\norm{\nabla^2\phi_j(u)}_{\mathrm{op}}\le H_j$ on the region reached by the perturbation, then
\[
    \norm{\nabla\phi_j(x+t\sigma G)-\nabla\phi_j(x)}_2
    \le
    H_j t\sigma \norm{G}_2 .
\]
Therefore
\[
    \eta_j(x,\sigma)
    \le
    H_j\sigma
    \E\norm{G}_2^2
    \int_0^1 t\,dt
    =
    \frac{H_j}{2}\sigma n,
\]
and Lemma~\ref{lem:gaussian_sensitivity} gives
\[
\left|
S_j(x;\sigma)
-
\sqrt{\frac{2}{\pi}}\sigma\norm{\nabla\phi_j(x)}_2
\right|
\le
\frac{H_j}{2}n\sigma^2 .
\]
Thus the previous Taylor-style bound is recovered as a special case.

\paragraph{Piecewise-affine ReLU special case.}
Suppose $\phi_j$ is $L$-Lipschitz and piecewise affine, and suppose $x$ is not on an activation boundary. Let $a_x$ be the affine gradient in the activation region containing $x$, and let $E_{\mathrm{cross}}$ be the event that the segment $\{x+t\sigma G:t\in[0,1]\}$ crosses an activation boundary. On $E_{\mathrm{cross}}^c$,
\[
    \phi_j(x+\sigma G)-\phi_j(x)
    =
    \sigma a_x^\top G.
\]
Hence
\[
\begin{aligned}
&\left|
S_j(x;\sigma)
-
\sqrt{\frac{2}{\pi}}\sigma\norm{a_x}_2
\right| \\
&\qquad\le
\E\left[
\left|
\abs{\phi_j(x+\sigma G)-\phi_j(x)}
-
\abs{\sigma a_x^\top G}
\right|
\1\{E_{\mathrm{cross}}\}
\right]  \\
&\qquad\le
2L\sigma \E\left[\norm{G}_2\1\{E_{\mathrm{cross}}\}\right]
\le
2L\sigma\sqrt{n\,\Prob(E_{\mathrm{cross}})} .
\end{aligned}
\]
Thus for ReLU networks the local-gradient relation is exact within a fixed activation region, with an error controlled by the probability of crossing a boundary.

\paragraph{Interpretation.}
The estimand is the expected absolute scalar deviation
\[
S_j(x;\sigma)=\E_{\varepsilon}\abs{\phi_j(x+\varepsilon)-\phi_j(x)} .
\]
The implementation estimates this finite-noise quantity directly using elementwise absolute differences. The gradient formula explains the behavior of the quantity under additional regularity; it is not required for defining \textsc{NCSP}.

\subsection{Finite-sample concentration and retained-sensitivity optimality}
\label{app:finite_sample_proof}

\begin{proof}[Proof of Proposition~\ref{prop:finite_sample}]
Fix a class $c$ and coordinate $j$. Let
\[
    U_i^{(c,j)}
    =
    \abs{\phi_j(T_\sigma(X_i))-\phi_j(X_i)}
\]
for i.i.d. samples conditional on $Y=c$. Then
\[
    d_{c,j}
    =
    \frac{1}{N_e}
    \sum_{i=1}^{N_e}
    U_i^{(c,j)} .
\]
Bernstein's inequality for sub-exponential variables and a union bound over
the $Cd$ class--coordinate pairs give
\[
    \max_{c\in[C],j\in[d]}
    \abs{d_{c,j}-S_{c,j}}
    \le
    K\max\left\{
    \nu\sqrt{\frac{\log(2Cd/\delta)}{N_e}},
    b\frac{\log(2Cd/\delta)}{N_e}
    \right\}
\]
with probability at least $1-\delta$, which is
Eq.~\eqref{eq:uniform_subexponential}.

Now work on the event
\[
    \max_{c,j}\abs{d_{c,j}-S_{c,j}}\le \epsilon_N .
\]
For exact top-$k$ recovery, let $S_{c,(1)}\ge \cdots\ge S_{c,(d)}$ denote the sorted sensitivities. If
\[
    S_{c,(k)}-S_{c,(k+1)}>2\epsilon_N,
\]
then every population top-$k$ coordinate has empirical sensitivity larger than every non-top-$k$ coordinate, so $\widehat P_c=P_c^\star(k)$.

For near-optimality, let
\[
    P_c^\star(k)\in \operatorname*{arg\,min}_{\abs{P}=k}R_c(P)
\]
be a population top-$k$ set. Equivalently, $P_c^\star(k)$ maximizes $\sum_{j\in P}S_{c,j}$ among all sets of size $k$. Since $\widehat P_c$ maximizes empirical sensitivity mass,
\[
    \sum_{j\in \widehat P_c}d_{c,j}
    \ge
    \sum_{j\in P_c^\star(k)}d_{c,j}.
\]
Using uniform concentration on both sets,
\[
    \sum_{j\in \widehat P_c}S_{c,j}
    \ge
    \sum_{j\in \widehat P_c}d_{c,j}-k\epsilon_N
    \ge
    \sum_{j\in P_c^\star(k)}d_{c,j}-k\epsilon_N
    \ge
    \sum_{j\in P_c^\star(k)}S_{c,j}-2k\epsilon_N .
\]
Subtracting both sides from $\sum_{j=1}^d S_{c,j}$ gives
\[
    R_c(\widehat P_c)
    \le
    R_c(P_c^\star(k))+2k\epsilon_N
    =
    \min_{\abs{P}=k}R_c(P)+2k\epsilon_N .
\]

Finally, if Assumption~\ref{ass:sensitivity_gap} holds with $\gamma_c>2\epsilon_N$, then for every $j\in B_c$ and $\ell\notin B_c$,
\[
    d_{c,j}
    \ge
    S_{c,j}-\epsilon_N
    >
    S_{c,\ell}+\epsilon_N
    \ge
    d_{c,\ell}.
\]
Thus every coordinate in $B_c$ ranks above every coordinate outside $B_c$. Since $k\ge |B_c|$, all coordinates in $B_c$ are included in $\widehat P_c$.
\end{proof}

\paragraph{Bounded special case.}
If $U_{c,j}\in[0,B]$ almost surely, Hoeffding's inequality gives the sharper
radius
\[
    \epsilon_N
    =
    B\sqrt{\frac{\log(2Cd/\delta)}{2N_e}}.
\]
The bounded result is a special case and is not inferred from Gaussian noise,
which has unbounded support. A global Lipschitz condition on $\phi_j$ instead
controls $U_{c,j}$ by $L_j\norm{\varepsilon}_2$ and supplies the light-tail
condition used in the main proposition.

\paragraph{What the proposition does and does not imply.}
The proposition first guarantees recovery of the population sensitivity mask, not recovery of nuisance coordinates by itself. Nuisance recovery additionally requires an alignment condition such as Assumption~\ref{ass:sensitivity_gap}. Without such an alignment condition, no sensitivity-only ranking method can guarantee nuisance recovery; see Appendix~\ref{app:identifiability}.

\subsection{Convexity and norm control of the constrained refit}
\label{app:convexity_proof}

\begin{proof}[Proof of Proposition~\ref{prop:convexity}]
For fixed features $h_i=\phi(x_i)$, the multiclass logits $Wh_i$ are affine in $W$. The softmax cross-entropy is convex in its logits, and composition with an affine map preserves convexity. The feasible set
\[
    \{W: W_{c,j}=0 \;\; \forall c\in[C],\; j\in \widehat P_c\}
\]
is an affine subspace. Hence the constrained refit objective is convex on the feasible set. Adding $\lambda\norm{W}_F^2/2$ makes the objective strongly convex in the free coordinates whenever $\lambda>0$.

For the norm bound, note that $W=0$ is feasible. At $W=0$, the softmax distribution is uniform, so the average cross-entropy is $\log C$. Since $\widehat W$ minimizes the constrained objective,
\[
    \frac{1}{n}\sum_{i=1}^n
    \ell_{\mathrm{ce}}(\widehat W\phi(x_i),y_i)
    +
    \frac{\lambda}{2}\norm{\widehat W}_F^2
    \le
    \log C .
\]
The cross-entropy term is nonnegative, so
\[
    \frac{\lambda}{2}\norm{\widehat W}_F^2
    \le
    \log C .
\]
Rearranging gives
\[
    \norm{\widehat W}_F
    \le
    \sqrt{\frac{2\log C}{\lambda}}
    =
    R_\lambda .
\]
\end{proof}

\subsection{Post-refit logit stability}
\label{app:logit_stability_proof}

\begin{proof}[Proof of Proposition~\ref{prop:logit_stability}]
Let
\[
    \Delta\phi(x)=\phi(T_\sigma(x))-\phi(x).
\]
Because $\widehat W_{c,j}=0$ for all $j\in \widehat P_c$,
\[
\begin{aligned}
    \abs{\widehat z_c(T_\sigma(x))-\widehat z_c(x)}
    &=
    \abs{\widehat W_c^\top \Delta\phi(x)} \\
    &=
    \left|
    \sum_{j\notin \widehat P_c}
    \widehat W_{c,j}\Delta\phi_j(x)
    \right| \\
    &\le
    \norm{\widehat W_c}_\infty
    \sum_{j\notin \widehat P_c}\abs{\Delta\phi_j(x)} \\
    &\le
    R_\lambda
    \sum_{j\notin \widehat P_c}\abs{\Delta\phi_j(x)} ,
\end{aligned}
\]
where the last inequality uses $\norm{\widehat W_c}_\infty\le\norm{\widehat W}_F\le R_\lambda$ from Proposition~\ref{prop:convexity}. Taking expectation conditional on $Y=c$ gives
\[
\begin{aligned}
    \E\!\left[
    \abs{\widehat z_c(T_\sigma(X))-\widehat z_c(X)}
    \mid Y=c
    \right]
    &\le
    R_\lambda
    \sum_{j\notin \widehat P_c}
    \E\!\left[
    \abs{\Delta\phi_j(X)}
    \mid Y=c
    \right]  \\
    &=
    R_\lambda
    \sum_{j\notin \widehat P_c}S_{c,j}
    =
    R_\lambda R_c(\widehat P_c).
\end{aligned}
\]
The finite-sample near-optimal bound follows by substituting Eq.~\eqref{eq:near_opt_retained_sensitivity}.
\end{proof}

\paragraph{Relation to fixed-head pruning.}
For a fixed, non-refit head, the triangle inequality gives
\[
    \abs{z_c(T_\sigma(x))-z_c(x)}
    \le
    \sum_{j=1}^d
    \abs{W_{c,j}}\abs{\Delta\phi_j(x)} ,
\]
and pruning row-$c$ coordinates $P_c$ removes the corresponding terms. This fixed-head bound is useful intuition, but it would suggest ranking by $\abs{W_{c,j}}S_{c,j}$. Proposition~\ref{prop:logit_stability} is better aligned with \textsc{NCSP}: after the $\ell_2$-regularized refit, the head norm is controlled, so pruning by sensitivity alone yields a post-refit retained-sensitivity guarantee.

\subsection{Prediction and KL stability}
\label{app:prediction_kl_proof}

For an input class $y$ and representation coordinate $j$, define
\[
    S_{y,j}=\E[\abs{\Delta\phi_j(X)}\mid Y=y],
    \qquad
    V_{y,j}=\E[(\Delta\phi_j(X))^2\mid Y=y].
\]

\begin{proposition}[Cross-row expected stability]
\label{prop:cross_row_stability}
For input class $y$ and logit row $r$, the masked/refit head satisfies
\begin{equation}
    \E[\abs{\Delta z_r(X)}\mid Y=y]
    \le
    R_\lambda\sum_{j\notin \widehat P_r}S_{y,j}.
    \label{eq:cross_row_logit_bound}
\end{equation}
Moreover,
\begin{equation}
    \E[\KL(p(\cdot\mid X)\|p(\cdot\mid T_\sigma(X)))\mid Y=y]
    \le
    \frac{R_\lambda^2}{2}
    \sum_{r=1}^{C}\sum_{j\notin \widehat P_r}V_{y,j}.
    \label{eq:expected_kl_bound}
\end{equation}
Thus multiclass stability on class-$y$ inputs requires control of every row
mask under the class-$y$ input distribution; it does not follow from the
row-matched bound alone.
\end{proposition}

\begin{corollary}[Pointwise prediction and KL stability]
\label{cor:prediction_kl_stability}
For a masked/refit head $W$, define the class-$c$ logit drift
\[
    \delta_c(x)
    =
    \abs{z_c(T_\sigma(x))-z_c(x)} .
\]
If $y$ is the clean predicted class and
\[
    z_y(x)-\max_{r\ne y}z_r(x)
    >
    \delta_y(x)+\max_{r\ne y}\delta_r(x),
\]
then the prediction is unchanged by the perturbation $T_\sigma$. Moreover, for
\[
    p(\cdot\mid x)=\operatorname{softmax}(z(x)),
    \qquad
    q(\cdot\mid x)=\operatorname{softmax}(z(T_\sigma(x))),
\]
\begin{equation}
    \KL\!\left(p(\cdot\mid x)\,\middle\|\,q(\cdot\mid x)\right)
    \le
    \frac{1}{2}\norm{z(T_\sigma(x))-z(x)}_2^2 .
    \label{eq:kl_logit_bound}
\end{equation}
\end{corollary}

Finally, the sensitivity theory can be connected to group robustness only under an additional representation assumption.

\begin{proof}[Proof of Corollary~\ref{cor:prediction_kl_stability}]
Let $y=\arg\max_c z_c(x)$ be the clean predicted class. For any competitor $r\ne y$,
\[
    z_y(T_\sigma(x))
    \ge
    z_y(x)-\delta_y(x),
    \qquad
    z_r(T_\sigma(x))
    \le
    z_r(x)+\delta_r(x).
\]
Therefore $z_y(T_\sigma(x))>z_r(T_\sigma(x))$ for all $r\ne y$ whenever
\[
    z_y(x)-z_r(x)
    >
    \delta_y(x)+\delta_r(x)
    \qquad
    \forall r\ne y .
\]
The stated sufficient condition implies this inequality for every competitor, so the prediction is unchanged.

For the KL bound, let
\[
    F(z)=\log\sum_{c=1}^C e^{z_c}.
\]
The softmax distribution is $\nabla F(z)$. If
\[
    p=\operatorname{softmax}(z),
    \qquad
    q=\operatorname{softmax}(z'),
\]
then
\[
    \KL(p\|q)
    =
    F(z')-F(z)-\nabla F(z)^\top(z'-z).
\]
This is the Bregman divergence of $F$. The Hessian of $F$ is the covariance matrix of a categorical distribution, whose operator norm is at most $1$. Hence $F$ is $1$-smooth, and
\[
    F(z')-F(z)-\nabla F(z)^\top(z'-z)
    \le
    \frac{1}{2}\norm{z'-z}_2^2 .
\]
Taking $z'=z(T_\sigma(x))$ proves Eq.~\eqref{eq:kl_logit_bound}.
\end{proof}

\begin{proof}[Proof of Proposition~\ref{prop:cross_row_stability}]
Equation~\eqref{eq:cross_row_logit_bound} follows from the same triangle
inequality as Proposition~\ref{prop:logit_stability}, conditioning on $Y=y$
while retaining row $r$. For the KL bound, apply
Eq.~\eqref{eq:kl_logit_bound} and, for every row $r$,
\[
    (\Delta z_r)^2
    =
    (\widehat W_r^\top\Delta\phi)^2
    \le
    \norm{\widehat W_r}_2^2
    \sum_{j\notin\widehat P_r}(\Delta\phi_j)^2
    \le
    R_\lambda^2
    \sum_{j\notin\widehat P_r}(\Delta\phi_j)^2.
\]
Summing over rows and taking expectation conditional on $Y=y$ proves
Eq.~\eqref{eq:expected_kl_bound}.
\end{proof}

\subsection{Conditional invariance under nuisance shifts}
\label{app:causal_view}

\begin{proposition}[Conditional invariance under nuisance shifts]
\label{prop:causal_shift}
Let $X=g(S,Z)$, where $Y=h(S)$ and $Z$ is non-causal for the target. Suppose the frozen representation decomposes as
\[
    \phi(g(S,Z))
    =
    \phi^{\mathrm{sem}}(S)
    +
    \phi^{\mathrm{bias}}(Z)
    +
    \xi(S,Z),
\]
and suppose that for each row $c$, the nuisance component used by that row is supported on $B_c$. If $B_c\subseteq \widehat P_c$ for all $c$ and $\xi=0$, then every feasible masked head has logits that depend only on $S$. Consequently, for any two distributions $P$ and $Q$ satisfying $P(S,Y)=Q(S,Y)$ but allowing arbitrary shifts in $P(Z\mid S,Y)$, the population loss of any feasible masked head is identical under $P$ and $Q$. If instead $\max_c\abs{W_c^\top \xi(S,Z)}\le \eta$, then the masked classifier can differ from the ideal semantic classifier only on examples whose semantic margin is at most $2\eta$.
\end{proposition}

\begin{proof}[Proof of Proposition~\ref{prop:causal_shift}]
For a feasible masked head, $W_{c,j}=0$ for every $j\in \widehat P_c$. If $B_c\subseteq\widehat P_c$, then row $c$ cannot use any coordinate in its nuisance support. When $\xi=0$,
\[
    \phi(g(S,Z))
    =
    \phi^{\mathrm{sem}}(S)
    +
    \phi^{\mathrm{bias}}(Z).
\]
By the support assumption, the direct row-$c$ nuisance contribution is supported only on $B_c$, and those entries are zeroed by the mask. Thus
\[
    W_c^\top \phi(g(S,Z))
    =
    W_c^\top \phi^{\mathrm{sem}}(S)
\]
for every class $c$. All logits therefore depend only on $S$, not on $Z$.

Let $P$ and $Q$ be two distributions with the same marginal distribution over $(S,Y)$ but different nuisance conditionals. Since the logits and loss depend only on $(S,Y)$, the population loss under $P$ equals the population loss under $Q$.

For the approximate case, write
\[
    z_c(S,Z)
    =
    z^{\mathrm{sem}}_c(S)+e_c(S,Z),
    \qquad
    \abs{e_c(S,Z)}\le \eta .
\]
If the ideal semantic classifier is correct with margin
\[
    m_{\mathrm{sem}}(S,Y)
    =
    z^{\mathrm{sem}}_Y(S)
    -
    \max_{r\ne Y}z^{\mathrm{sem}}_r(S)
    >
    2\eta ,
\]
then
\[
    z_Y(S,Z)
    \ge
    z^{\mathrm{sem}}_Y(S)-\eta
    >
    \max_{r\ne Y}z^{\mathrm{sem}}_r(S)+\eta
    \ge
    \max_{r\ne Y}z_r(S,Z),
\]
so the masked classifier is also correct. Hence the masked classifier can differ from the ideal semantic classifier only on examples with semantic margin at most $2\eta$.
\end{proof}

\paragraph{Interpretation.}
Proposition~\ref{prop:causal_shift} is a conditional result. It says that if sensitivity pruning covers the row-wise head-accessible nuisance support and stable semantic coordinates remain available, then the final head no longer directly depends on the nuisance factor. This is the formal version of the two-subspace story: sensitivity identifies a removable nuisance support; constrained refitting recovers a classifier in the remaining semantic subspace.

\subsection{A necessary identifiability condition}
\label{app:identifiability}

The sensitivity-gap assumption is needed beyond the proof. Some alignment between sensitivity and nuisance structure is necessary for any method that observes only coordinate sensitivities.

\begin{proposition}[No sensitivity-only nuisance recovery without alignment]
\label{prop:impossibility}
Consider two coordinates and a pruning budget $k=1$. Suppose a pruning rule observes only the sensitivity vector $(S_{c,1},S_{c,2})$. If $S_{c,1}=S_{c,2}$, and there are two possible representations consistent with this same sensitivity vector---one in which coordinate $1$ is the nuisance coordinate and one in which coordinate $2$ is the nuisance coordinate---then no deterministic sensitivity-only rule can recover the nuisance coordinate in both representations. Any randomized rule fails with probability at least $1/2$ in one of the two representations.
\end{proposition}

\begin{proof}
Because the two representations have the same observed sensitivity vector, the pruning rule must produce the same output distribution in both cases. A deterministic rule chooses either coordinate $1$ or coordinate $2$; whichever coordinate it chooses, it fails in the representation where the other coordinate is the nuisance coordinate. For a randomized rule, let $p$ be the probability of choosing coordinate $1$. The failure probability is $1-p$ in the representation where coordinate $1$ is nuisance and $p$ in the representation where coordinate $2$ is nuisance. The maximum of these two failure probabilities is at least $1/2$.
\end{proof}

This lower bound explains the scope of \textsc{NCSP}: sensitivity can identify nuisance coordinates only when the learned representation creates a measurable sensitivity--nuisance alignment, such as the gap tested by the diagnostics in Appendix~\ref{app:diagnostic_protocols}.

\subsection{Frequency is one possible mechanism, not the assumption}
\label{app:frequency_mechanism}

Lemma~\ref{lem:gaussian_sensitivity} links finite-noise sensitivity to path-integrated input-gradient response. In background- or texture-biased vision datasets, nuisance cues are often spatially localized, texture-like, or high-frequency, which can produce larger gradients than smoother object-level evidence~\citep{geirhos2018imagenet,ilyas2019adversarial,yin2019fourier,wang2020high}. A sinusoidal example illustrates this mechanism: if $f(t)=\sin(kt)$, then $\abs{f'(t)}=\abs{k\cos(kt)}$, so gradient magnitude scales with frequency.

This explains why a sensitivity gap often appears in the benchmarks studied here. \textsc{NCSP} does not hard-code it as a prior. The method ranks coordinates by measured class-conditional brittleness in the trained representation. It can therefore succeed when the nuisance is a brittle foreground feature, and it can fail when the nuisance is stable or when semantic evidence is itself sensitive. Appendix~\ref{app:reversed_waterbirds} provides a role-reversal stress test supporting this interpretation.

\section{Algorithmic details, variants, and complexity}
\label{app:algorithmic_details}

\subsection{Tensor shapes and sensitivity estimation}
\label{app:tensor_shapes}

For a batch $X_b\in\mathbb{R}^{B\times C_{\mathrm{in}}\times H\times W}$, \textsc{NCSP} computes clean features
\[
H_b=\phi(X_b)\in\mathbb{R}^{B\times d}
\]
and perturbed features
\[
H_b^\sigma=\phi(T_\sigma(X_b))\in\mathbb{R}^{B\times d}.
\]
It accumulates
\[
\sum_{x\in S_c}
\lvert \phi(T_\sigma(x))-\phi(x)\rvert
\]
separately for each class $c$ and divides by the number of sampled examples in that class. For ResNet-18, $d=512$ after global average pooling. For ResNet-50, $d=2048$. For ViT-B/16, we apply the same coordinate-level procedure to the pooled representation used by the linear classification head.

Noise is injected after standard input normalization and before the frozen backbone. Unless otherwise stated, the main experiments use one noisy copy per clean example. Multiple noisy copies can reduce estimator variance, but we did not find this necessary for the reported budgets.

\subsection{Mask enforcement}
\label{app:mask_enforcement}

During head refit, masked entries are kept exactly zero. In implementation, after each optimizer step we multiply the head by the binary free-coordinate mask,
\[
W \leftarrow W\odot M,
\]
where $M_{c,j}=0$ for $j\in P_c$ and $M_{c,j}=1$ otherwise. This projected update is equivalent to optimizing over the constrained parameterization in which masked entries are removed.

\subsection{Fixed and adaptive pruning budgets}
\label{app:adaptive_pruning}

The main experiments use a fixed pruning ratio $\tau=0.25$ for simplicity and comparability across datasets. The fixed-ratio version is useful as a transparent baseline: every class prunes exactly $k=\lceil \tau d\rceil$ head connections.

We also evaluate an adaptive variant that sets the pruning ratio from the dispersion of the class-conditional sensitivity distribution. Let
\[
\mathrm{CV}_c
=
\frac{\mathrm{std}(d_c)}{\mathrm{mean}(d_c)+\epsilon},
\]
where $\epsilon>0$ is a small numerical constant. The adaptive ratio is
\[
\tau_c
=
\mathrm{clip}\bigl(\alpha\,\mathrm{CV}_c,\tau_{\min},\tau_{\max}\bigr),
\qquad
k_c=\lceil \tau_c d\rceil .
\]
This rule increases pruning only when the class-$c$ sensitivity distribution has a pronounced unstable tail. When the distribution is tight, $\tau_c$ remains small, indicating that the probe has not exposed a clear brittle subspace. We use the fixed $\tau=0.25$ setting in the main paper and report the adaptive variant as a robustness check in Appendix~\ref{app:adaptive_results}.

A safety-oriented extension may instead set $k_c=0$ and return the original
row when the estimated top-$k$ gap does not exceed its concentration radius or
when top-sensitive removal is no safer on label-only validation data than
matched random and bottom-sensitive controls. This abstaining rule is a
recommended screening procedure, not the fixed-ratio method evaluated in the
main tables.

\subsection{Computational complexity}
\label{app:complexity}

Sensitivity estimation uses two frozen-backbone forward passes per sampled example: one clean and one perturbed. For $C$ classes and budget $N_e$ per class, the additional cost is
$2 C N_e$ frozen-backbone forward passes. The refit optimizes only the linear head. With pruning ratio $\tau$, the number of free head parameters is
\[
C(d-\lceil \tau d\rceil).
\]
Memory usage is dominated by standard forward activations and the $C\times d$
sensitivity and mask matrices. All reported experiments used one NVIDIA RTX
A4000 GPU. The post-hoc stage requires paired frozen-backbone forward passes
and optimization of the linear head; it does not backpropagate through the
backbone.

\subsection{Annotation and training-footprint comparison}
\label{app:footprint_comparison}

Table~\ref{tab:footprint_comparison} summarizes the design-space distinction between \textsc{NCSP} and representative label-free or weakly supervised debiasing methods. The table complements the empirical comparison. It shows that \textsc{NCSP} is a post-hoc coordinate-level intervention, whereas methods such as JTT, FEED, XRM, and anomaly-detection approaches typically act at the sample, environment, or training-pipeline level.

\begin{table}[t]
\centering
\small
\caption{Annotation and training footprint of representative debiasing approaches. ``Group labels'' refers to use of nuisance/group annotations for training or model selection, not final evaluation.}
\label{tab:footprint_comparison}
\resizebox{\linewidth}{!}{%
\begin{tabular}{lcccc}
\toprule
Method & Group labels for debiasing? & Retrains backbone? & Aux. model or env. discovery? & Primary intervention \\
\midrule
Group DRO~\citep{sagawa2019distributionally} & Yes & Yes & No & Worst-group objective \\
JTT~\citep{liu2021just} & No & Yes & Uses error set & Sample reweighting/retraining \\
DFR~\citep{kirichenko2023last} & Uses group-balanced val & No & No & Last-layer retraining \\
FEED~\citep{zare2024feed} & No & Yes & Environment discovery & Invariant learning pipeline \\
XRM~\citep{pezeshki2024xrm} & No & Modifies training/refit pipeline & Environment discovery & Cross-risk minimization \\
Anomaly-based debiasing~\citep{pastore2025anomaly} & No & Method-dependent & Anomaly/slice discovery & Sample-level bias discovery \\
\textsc{NCSP} & No & No & No & Coordinate-level head masking and refit \\
\bottomrule
\end{tabular}}
\end{table}

\section{Dataset statistics and evaluation details}
\label{app:datasets}

\par{\textbf{Waterbirds}}
\label{app:waterbirds_details}
Waterbirds combines CUB bird photographs with Places backgrounds. The label is bird type and the nuisance attribute is background. The training distribution is highly skewed, while validation and test sets support group evaluation. Group labels are used only for reporting average and worst-group accuracy.

\begin{table}[h]
\centering
\small
\caption{Waterbirds group statistics. Minority groups are bias-conflicting groups.}
\label{tab:waterbirds_stats}
\begin{tabular}{l l r r r}
\toprule
Label $Y$ & Background $Z$ & Train & Val & Test \\
\midrule
Landbird & Land & 3498 & 467 & 2255 \\
Landbird & Water & 184 & 466 & 2255 \\
Waterbird & Land & 56 & 133 & 642 \\
Waterbird & Water & 1057 & 133 & 642 \\
\midrule
Total & -- & 4795 & 1199 & 5794 \\
\bottomrule
\end{tabular}
\end{table}

\par{\textbf{BAR}}
\label{app:bar_details}
BAR contains six action classes, each correlated with a typical background context during training. The test set removes the biased backgrounds, so average test accuracy is the primary metric and worst-group accuracy is not well-defined under the standard split.

\begin{table}[h]
\centering
\small
\caption{BAR action classes and associated biased contexts.}
\label{tab:bar_stats}
\begin{tabular}{l l r}
\toprule
Action class & Bias-aligned context & Total images \\
\midrule
Climbing & Rock wall & 326 \\
Diving & Underwater & 520 \\
Fishing & Water surface & 163 \\
Racing & Racetrack & 336 \\
Throwing & Grass field & 317 \\
Vaulting & Gym indoor & 279 \\
\bottomrule
\end{tabular}
\end{table}

\par{\textbf{MetaShift}}
\label{app:metashift_details}
We use the cat-versus-dog subset with indoor/outdoor context shift. The test set is balanced across subpopulations to support worst-group evaluation. Group labels are used only for reporting.

\par{\textbf{FB-CMNIST}}
\label{app:fbcmnist_details}
FB-CMNIST introduces foreground and background color shortcuts with controllable training bias ratios $q\in\{0.90,0.95,0.99\}$ and evaluates on an unbiased test set.

\subsection{Dataset sizes}
\label{app:dataset_sizes}

\begin{table}[!h]
\centering
\small
\caption{Dataset sizes used in the experiments.}
\label{tab:dataset_sizes}
\begin{tabular}{l r r r r}
\toprule
Dataset & Classes & Train & Val & Test \\
\midrule
Waterbirds & 2 & 4795 & 1199 & 5794 \\
BAR & 6 & 1941 & 327 & 327 \\
MetaShift & 2 & 1608 & 288 & 288 \\
FB-CMNIST & 10 & 60000 & 12000 & 10000 \\
\bottomrule
\end{tabular}
\end{table}

\subsection{CelebA scope-boundary experiment}
\label{app:celeba_setup}

CelebA is included as a scope-boundary experiment rather than a main benchmark. The target is blond hair and the nuisance attribute is gender. This setting is challenging for \textsc{NCSP} because the gender--hair-color shortcut may be encoded deeply in the backbone and may not appear as a cleanly separable final-layer brittle subspace. We therefore use CelebA to clarify failure modes, not to claim universal subpopulation-shift robustness. Results are reported in Appendix~\ref{app:celeba_failure}.

\section{Hyperparameters, optimization, and reproducibility}
\label{app:hyperparameters}

\begin{table}[t]
\centering
\small
\caption{Hyperparameters used for \textsc{NCSP}. The backbone is frozen during sensitivity estimation and constrained head refit.}
\label{tab:hyperparameters}
\resizebox{0.80\linewidth}{!}{%
\begin{tabular}{lcccc}
\toprule
Parameter & Waterbirds & BAR & MetaShift & FB-CMNIST \\
\midrule
Backbone & ResNet-18 & ResNet-18 & ResNet-18 & ResNet-18 \\
Optimizer for head refit & Adam & SGD & Adam & SGD \\
Learning rate & 0.01 & 0.01 & 0.001 & 0.01 \\
Weight decay & $10^{-4}$ & $10^{-4}$ & $10^{-4}$ & $5\times10^{-4}$ \\
Momentum & -- & 0.9 & 0.9 & 0.9 \\
Batch size & 64 & 128 & 128 & 128 \\
Refit epochs & 30 & 30 & 50 & 30 \\
Sensitivity budget $N_e$ & 100 & 100 & 500 & 100 \\
Pruning ratio $\tau$ & 0.25 & 0.25 & 0.25 & 0.25 \\
Noise level $\sigma$ & 0.2 & 0.2 & 0.2 & 0.1 \\
\bottomrule
\end{tabular}}
\end{table}

\paragraph{Training and refit protocol.}
All main experiments begin with standard ERM training. During this initial ERM phase, the backbone is trained end-to-end. \textsc{NCSP} is applied post hoc: the backbone is frozen, sensitivities are estimated from paired clean/noisy forward passes, row-specific masks are formed, and only the linear classification head is re-optimized under the fixed mask constraints.

\paragraph{Model selection.}
Checkpoints are selected using label-only validation accuracy. For datasets with group annotations, group labels are used only for final reporting of group metrics, not for sensitivity estimation, pruning, head refit, or model selection. Thus ``group-label-free'' means free of nuisance/group labels during the debiasing procedure; it does not mean label-free classification.
As Table~\ref{tab:selection_audit} shows, this rule can miss the best WGA when
latent groups are skewed. Fixed hyperparameters avoid test-group tuning but do
not protect hidden groups. Group-aware or shifted validation should be used
whenever it is available.

\section{Diagnostic protocols and additional analyses}
\label{app:diagnostic_protocols}

\subsection{Reverse-pruning and nuisance-probe diagnostics}
\label{app:sanity_protocol}

The sanity checks in Figure~\ref{fig:stability_semantics_gap} test whether the sensitivity-gap condition is plausible for a trained representation. They are diagnostic analyses, not part of the \textsc{NCSP} training pipeline.

\paragraph{Reverse pruning.}
Coordinates are ranked by class-conditional sensitivity. We compare three interventions with the same pruning budget: pruning the top-$k$ most sensitive coordinates, pruning the bottom-$k$ least sensitive coordinates, and pruning $k$ random coordinates. If top-sensitive pruning preserves clean accuracy better than bottom-sensitive pruning, then the high-sensitivity subset is comparatively removable.

\paragraph{Probe dissociation.}
We train simple linear probes on high-sensitivity and low-sensitivity coordinate subsets to predict the target label $Y$ and nuisance attribute $Z$. The intended diagnostic pattern is a double dissociation: sensitive coordinates predict $Z$ better than $Y$, while stable coordinates predict $Y$ better than $Z$. This uses nuisance labels only for post-hoc analysis of the learned representation; \textsc{NCSP} itself does not use $Z$.

\subsection{Coordinate purity and signal concentration}
\label{app:coordinate_purity}

The sensitivity signal might be driven by only a few outlier coordinates, with many selected dimensions being false positives. We therefore analyze selected coordinates directly.

For each selected coordinate, we train a single-feature logistic probe to predict the nuisance attribute $Z$ and count the coordinate as nuisance-predictive if probe accuracy exceeds chance by at least $5\%$. We also report the Gini coefficient of the full sensitivity distribution. Low Gini with high selected-coordinate purity indicates a broad brittle subspace rather than a single spiking coordinate.

\begin{table}[t]
\centering
\small
\caption{Coordinate-level sensitivity diagnostics. Purity is measured by independent single-coordinate nuisance probes using a chance $+5\%$ threshold. The dissociation gap summarizes the first coordinate in the sensitivity ordering: positive values indicate nuisance preference for sensitive coordinates and label preference for stable coordinates.}
\label{tab:coordinate_purity}
\resizebox{\linewidth}{!}{%
\begin{tabular}{lcccccc}
\toprule
Dataset / backbone & $d$ & $k$ & $\tau$ & Sensitive-coordinate nuisance purity & Gini of sensitivity & Dissociation gap at $j=1$ \\
\midrule
BAR / ResNet-18 & 512 & 128 & 0.25 & 100\% $(128/128)$ & 0.117 & $+41\%$ \\
Waterbirds / ResNet-50 & 2048 & 512 & 0.25 & 100\% $(512/512)$ & 0.121 & $+38\%$ \\
\bottomrule
\end{tabular}}
\end{table}

\paragraph{Purity is stable across prefix sizes.}
On BAR/ResNet-18, the purity trend is stable as the prefix size varies with the pruning budget. At $k=64$, purity remains $100\%$; at $k=128$, purity remains $100\%$; and at $k=192$, purity is $98.4\%$. Thus the result is not an artifact of selecting exactly $128$ coordinates. The opposite $Y/Z$ dissociation between sensitive and stable subsets adds evidence beyond the high nuisance predictiveness of the selected coordinates.

\subsection{Attribution and sensitivity}
\label{app:attribution}

We compare global sensitivity with feature attribution scores. Sensitivity measures something different from attribution, even when coordinates cannot be semantically named: some high-attribution coordinates are stable, while others are unstable. \textsc{NCSP} targets the high-sensitivity subset and avoids relying on unsupported semantic labels for individual coordinates.

\begin{figure}[h]
    \centering
    \includegraphics[width=0.99\linewidth]{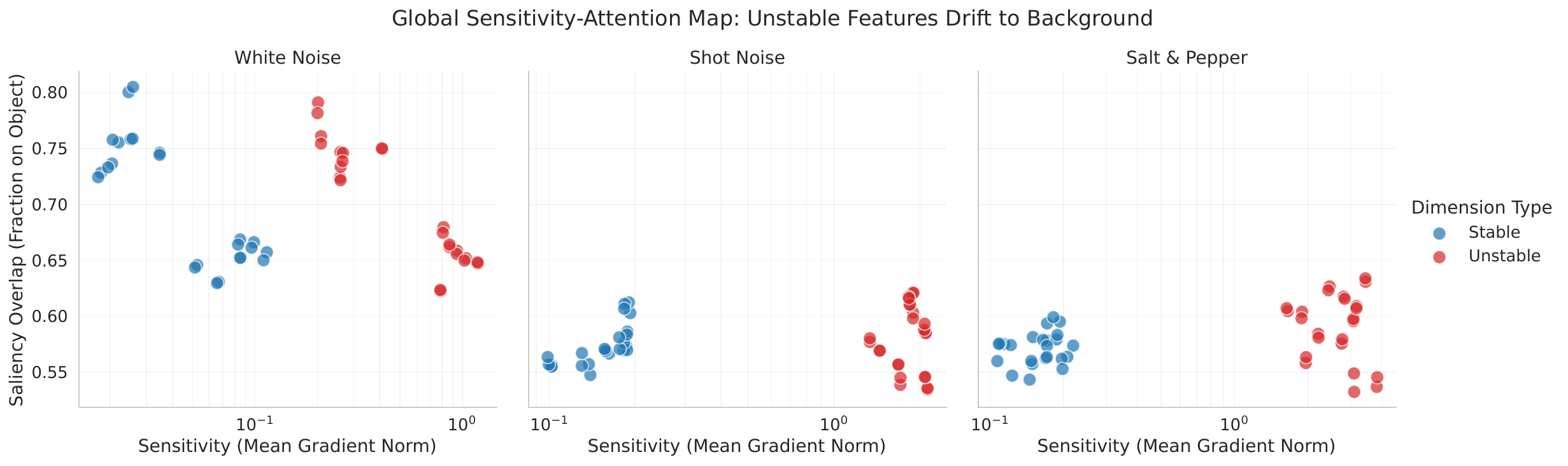}
    \caption{\textbf{Decoupling brittleness from importance.} Each point represents a feature dimension. The horizontal axis is empirical sensitivity $d_{c,j}$, and the vertical axis is the reported attribution or saliency statistic. High-attribution coordinates can be stable or unstable; \textsc{NCSP} targets high-sensitivity coordinates.}
    \label{fig:attribution_sensitivity}
\end{figure}

\paragraph{Note on qualitative visualizations.}
We do not rely on claims that individual feature dimensions have human-interpretable names. If Grad-CAM or feature-map visualizations are included, they should be presented as illustrative evidence only. The core evidence for \textsc{NCSP} is quantitative: reverse pruning, nuisance-probe dissociation, coordinate purity, predictive-stability reduction, and downstream group-shift performance.

\subsection{Spectral analysis}
\label{app:spectral}

Spectral analysis provides one empirical mechanism for the sensitivity gap in background- and texture-biased datasets. We rank final-layer channels by sensitivity, compute 2D Fourier spectra of pre-pooling activation maps, and compare radial power spectral density for stable and unstable groups. The high-sensitivity group has more high-frequency energy in the analyzed BAR feature maps. This is an empirical observation for these datasets, not a required assumption of \textsc{NCSP}.

\begin{figure}[h]
    \centering
    \includegraphics[width=0.99\linewidth]{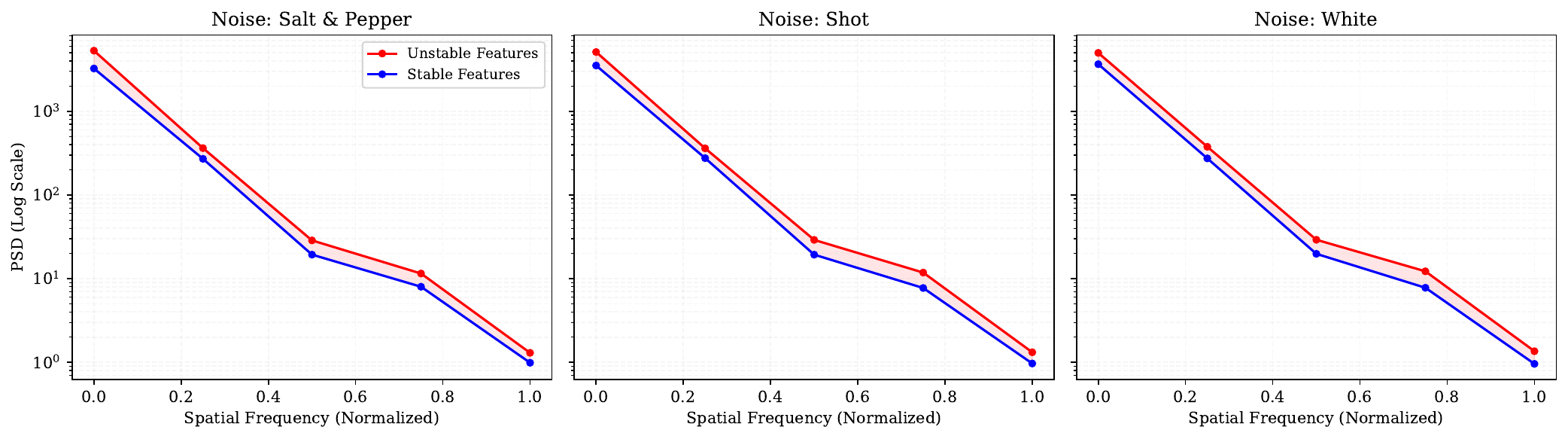}
    \caption{\textbf{Power spectral density of stable versus unstable features.} Unstable features show heavier high-frequency tails in the analyzed BAR feature maps. Frequency is one mechanism for the observed sensitivity gap, not a universal requirement.}
    \label{fig:spectral_psd}
\end{figure}

\subsection{L1 absolute deviation versus squared-difference sensitivity}
\label{app:l1_l2}

The sensitivity estimand in Eq.~\eqref{eq:population_sensitivity} is an expected absolute scalar deviation:
\[
S_{c,j}
=
\mathbb{E}\left[
\lvert \phi_j(T_\sigma(X))-\phi_j(X)\rvert
\,\middle|\, Y=c
\right].
\]
The empirical estimator therefore uses elementwise absolute differences. Lemma~\ref{lem:gaussian_sensitivity} treats this absolute-deviation estimand as a finite-noise perturbation modulus; in smooth or stable-gradient regions, it reduces to a quantity proportional to the local input-gradient norm. It does not imply that the estimator should use squared differences.

A squared-difference variant is possible, but it overemphasizes rare large deviations and was less stable in our BAR experiments. Since \textsc{NCSP} only needs a reliable coordinate ranking, not a high-variance estimate of perturbation energy, the absolute-deviation estimator is the natural implementation of the theory.

\begin{table}[t]
\centering
\small
\caption{BAR accuracy for absolute-deviation and squared-difference sensitivity variants.}
\label{tab:l1_l2}
\begin{tabular}{lcc}
\toprule
Sensitivity score & BAR accuracy & Comment \\
\midrule
Absolute difference & $89.64\pm1.02$ & Main method; estimates Eq.~\eqref{eq:population_sensitivity} \\
Squared difference & $87.31\pm1.44$ & More sensitive to rare large deviations \\
\bottomrule
\end{tabular}
\end{table}

\section{Additional experimental results}
\label{app:additional_results}

\subsection{Sensitivity estimation budget}
\label{app:sensitivity_budget}

\begin{figure}[h]
    \centering
    \includegraphics[width=0.8\linewidth]{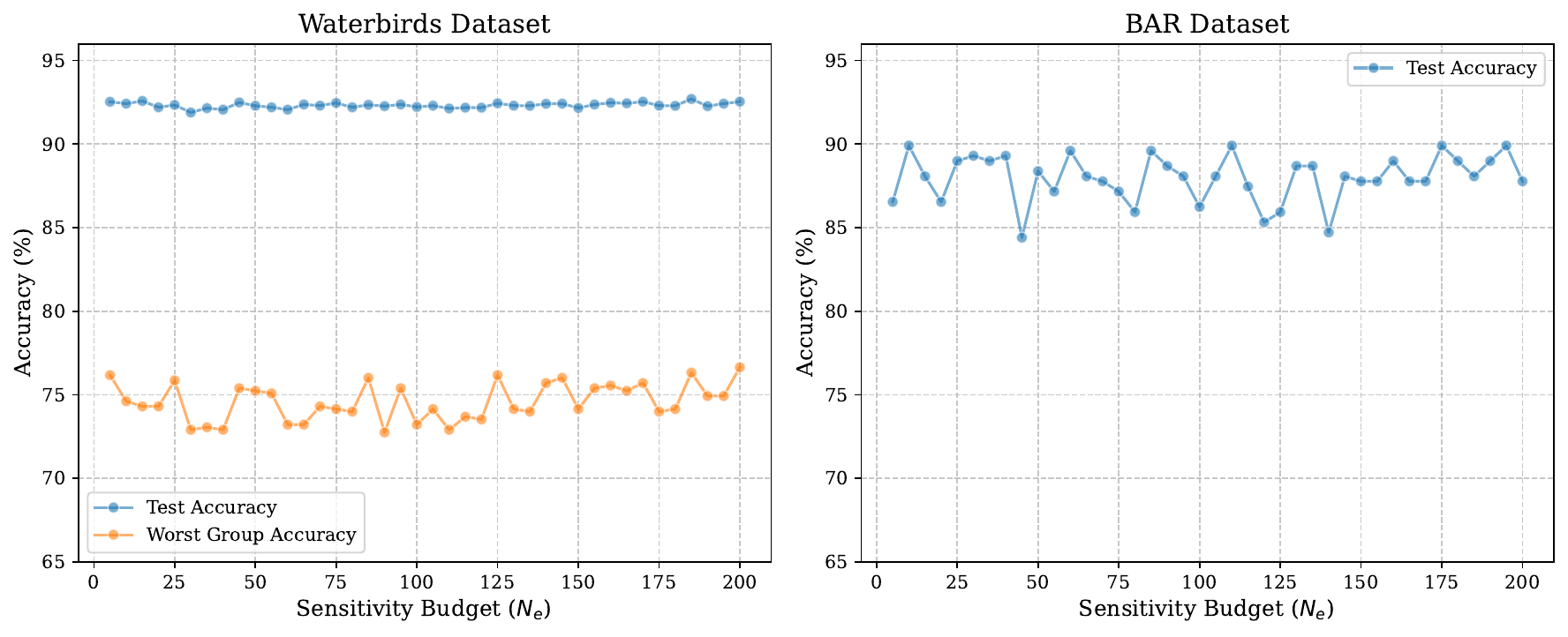}
    \caption{Test accuracy and, where applicable, WGA as a function of the
    per-class sensitivity budget $N_e$ on Waterbirds and BAR. The plot varies
    estimation budget while holding the pruning ratio fixed; it does not measure
    tolerance to arbitrary pruning.}
    \label{fig:sensitivity_budget}
\end{figure}

Performance stabilizes with modest estimation budgets. This is consistent with
Proposition~\ref{prop:finite_sample}: exact recovery requires a top-$k$ gap,
while near-optimal retained sensitivity depends on the uniform estimation error.

\subsection{Multi-backbone results}
\label{app:multi_backbone}

The main tables use ResNet-18 for fair comparison with prior baselines. To test whether the sensitivity signal is specific to ResNet-18, we also evaluate \textsc{NCSP} on ResNet-50, ConvNeXt, and ViT-B/16. We treat these results as architecture-portability diagnostics rather than direct comparisons with baselines that report only ResNet-18.

\begin{table}[t]
\centering
\small
\caption{Additional architecture results for \textsc{NCSP}. Main-paper comparisons use ResNet-18; larger-backbone results are diagnostic and should be reported with seed statistics when available.}
\label{tab:additional_backbones}
\begin{tabular}{lccc}
\toprule
Backbone & Waterbirds Avg. & Waterbirds WGA & BAR Avg. \\
\midrule
ResNet-18 & 97.11 & 79.43 & 89.64 \\
ResNet-50 & 95.32 & 90.03 & 91.44 \\
ConvNeXt & 96.00 & 86.83 & 96.94 \\
ViT-B/16 & 93.86 & 83.04 & 93.27 \\
\bottomrule
\end{tabular}
\end{table}

These results support the claim that class-conditional sensitivity pruning is not tied to one convolutional backbone. At the same time, architecture differences matter: ViT-B/16 achieves strong average accuracy but lower Waterbirds WGA than ResNet-50 and ConvNeXt under the same simple protocol. We therefore treat architecture generality as evidence of portability, not as a claim that the same hyperparameters are optimal for every representation.

\subsection{Per-class and per-group breakdowns}
\label{app:breakdowns}

Table~\ref{tab:bar_per_class} reports BAR per-class accuracy after \textsc{NCSP}. The gains are spread across classes; every class is well above the $60.51\%$ ERM average reported in the main paper. The lowest class is Throwing, suggesting that this action may retain more residual shortcut reliance or have less stable semantic headroom.

\begin{table}[t]
\centering
\small
\begin{minipage}[t]{0.47\linewidth}
\centering
\caption{BAR per-class accuracy for \textsc{NCSP} with ResNet-18.}
\label{tab:bar_per_class}
\begin{tabular}{lc}
\toprule
BAR class & Accuracy \\
\midrule
Climbing & 90.00 \\
Diving & 94.03 \\
Fishing & 85.00 \\
Racing & 92.86 \\
Throwing & 75.00 \\
Vaulting & 87.88 \\
\midrule
Average & 89.64 \\
\bottomrule
\end{tabular}
\end{minipage}
\hfill
\begin{minipage}[t]{0.47\linewidth}
\centering
\caption{MetaShift group accuracy for \textsc{NCSP}. Majority/minority labels refer to the training correlation.}
\label{tab:metashift_groups}
\begin{tabular}{lc}
\toprule
Group & Accuracy \\
\midrule
Cat / Indoor & 97.73 \\
Cat / Outdoor & 86.05 \\
Dog / Outdoor & 95.35 \\
Dog / Indoor & 86.05 \\
\midrule
Worst group & 86.05 \\
\bottomrule
\end{tabular}
\end{minipage}
\end{table}

For Waterbirds, we report worst-group accuracy in the main and multi-backbone tables.

\subsection{Role-reversal stress test on Waterbirds}
\label{app:reversed_waterbirds}

We test whether \textsc{NCSP} only prunes background-like features by reversing the Waterbirds prediction task: background becomes the target label, and bird type becomes the nuisance attribute. If the method were hard-coded to remove background or high-frequency texture, it should fail in this setting. Instead, it continues to identify the brittle nuisance direction.

\begin{table}[t]
\centering
\small
\caption{Reversed Waterbirds stress test. The target is background and the nuisance is bird type. ResNet18 (R18) with white/Gaussian noise is reported as mean $\pm$ standard deviation over three seeds.}
\label{tab:reversed_waterbirds}
\begin{tabular}{lcccccc}
\toprule
Backbone & White WGA & Shot WGA & S\&P WGA & White Avg. & Shot Avg. & S\&P Avg. \\
\midrule
ResNet-18 & $91.75\pm0.32$ & 91.71 & 91.66 & $95.10\pm0.18$ & 95.08 & 95.06 \\
ResNet-50 & 92.86 & 93.22 & 92.95 & 95.36 & 95.46 & 95.32 \\
\bottomrule
\end{tabular}
\end{table}

This result supports the intended interpretation: \textsc{NCSP} tracks class-conditional brittleness in the learned representation, not a fixed semantic category such as ``background.'' The role-reversal experiment also clarifies the frequency discussion in Appendix~\ref{app:frequency_mechanism}: frequency is one mechanism that can produce sensitivity, but the operational diagnostic is measured perturbation response.

\subsection{Adaptive pruning results}
\label{app:adaptive_results}

The adaptive pruning rule in Appendix~\ref{app:adaptive_pruning} reduces dependence on a fixed pruning ratio. We evaluate a global scaling factor $\alpha\in\{0.5,1.0,1.5,2.0\}$. Performance varies within a narrow range, suggesting that \textsc{NCSP} is not balanced on a sharply tuned pruning threshold.

\begin{table}[h]
\centering
\small
\caption{Adaptive pruning sensitivity to the global scaling factor $\alpha$. The rule sets $\tau_c=\mathrm{clip}(\alpha\,\mathrm{CV}_c,\tau_{\min},\tau_{\max})$.}
\label{tab:adaptive_pruning}
\begin{tabular}{lcc}
\toprule
Scaling range & BAR accuracy range & Waterbirds WGA range \\
\midrule
$\alpha\in\{0.5,1.0,1.5,2.0\}$ & 88.4--90.1 & 78.0--80.9 \\
\bottomrule
\end{tabular}
\end{table}

The fixed $\tau=0.25$ setting remains the main method because it is simple and directly comparable across experiments. The adaptive variant is useful when deploying \textsc{NCSP} on a new representation where the number of brittle coordinates is unknown.

\subsection{CelebA as a scope-boundary experiment}
\label{app:celeba_failure}

CelebA is a difficult case for \textsc{NCSP}. The gender--hair-color shortcut may be encoded in intermediate representations rather than as a separable brittle final-layer subspace. Consistent with the scope conditions in Section~\ref{sec:limitations_conclusion}, \textsc{NCSP} preserves high average accuracy but fails to substantially improve the Blond-Male worst group.

\begin{table}[!h]
\centering
\small
\caption{CelebA scope-boundary result for \textsc{NCSP}. Target is blond hair and nuisance attribute is gender. We include it as a failure case.}
\label{tab:celeba_failure}
\begin{tabular}{lc}
\toprule
Group & Accuracy \\
\midrule
Overall & 94.88 \\
Non-blond / Female & 92.89 \\
Non-blond / Male & 98.90 \\
Blond / Female & 93.55 \\
Blond / Male & 52.22 \\
\midrule
Worst group & 52.22 \\
\bottomrule
\end{tabular}
\end{table}

This negative result marks the boundary of the method. \textsc{NCSP} is a lightweight post-hoc intervention for settings in which shortcut directions are head-accessible and sensitivity-separated. When the shortcut is deeply entangled in the backbone, methods that retrain representations, infer environments, or explicitly optimize hard groups may be preferable.

\section{Additional controls and stress tests}
\label{app:additional_controls}

These controls isolate the sources of improvement and test the method outside
its favorable cases. Clean-data head refitting accounts for much of the gain
over ERM, sensitivity ranking does not uniformly beat matched masks, and
label-only selection does not guarantee WGA. Unless a table states otherwise,
the compared masked systems use the same data, pruning ratio, initialization,
optimizer, regularization, and refit budget.

\subsection{Component attribution}

\begin{table}[h]
\centering
\small
\caption{Controlled component ablation. BAR reports average accuracy; the
other cells report average accuracy/WGA.}
\label{tab:component_controls}
\begin{tabular}{lccc}
\toprule
System & BAR & Waterbirds & MetaShift \\
\midrule
Original ERM & 60.51 & 90.10/63.74 & 83.30/69.60 \\
Clean-data head refit only & 91.93 & 98.30/74.60 & 91.45/86.98 \\
Sensitivity mask only, no refit & 68.99 & 91.83/40.49 & 88.21/68.16 \\
Random equal-sparsity mask $+$ refit & 90.71 & 97.58/81.72 & 91.89/86.78 \\
$|W|\!\times\!$sensitivity mask $+$ refit & 92.08 & 97.39/78.42 & 91.91/86.22 \\
\ncsp & 89.64 & 97.11/79.43 & 92.49/86.05 \\
\bottomrule
\end{tabular}
\end{table}

Relative to refit only, \ncsp\ improves Waterbirds WGA by $4.83$ points and
MetaShift average accuracy by $1.04$ points, but it is worse on BAR,
Waterbirds average accuracy, and MetaShift WGA. Random masking also matches or
exceeds \ncsp\ on several metrics. The main-table gains therefore belong to the
complete pipeline; this ablation does not establish a uniform advantage for
sensitivity ranking.

\subsection{Label-only selection under latent-group skew}

For a configuration $\theta$, label-only validation accuracy is
$A_{\mathrm{val}}(\theta)=\sum_g\pi_g A_g(\theta)$. A small $\pi_g$ can hide a
large error for group $g$, so average validation accuracy cannot guarantee WGA.

\begin{table}[h]
\centering
\small
\caption{Label-only selection compared with a WGA oracle. Oracle regret is the
difference from the best WGA in the evaluated configuration set.}
\label{tab:selection_audit}
\begin{tabular}{llcccc}
\toprule
Dataset & Selection rule & Uses groups? & Test Avg. & Test WGA & Oracle regret \\
\midrule
Waterbirds & Original ERM & No & 90.10 & 63.74 & -- \\
Waterbirds & Fixed \ncsp & No & 97.11 & 79.43 & 2.49 \\
Waterbirds & Label-only selected & No & 97.23 & 79.12 & 2.80 \\
Waterbirds & WGA oracle & Yes & -- & 81.92 & 0 \\
MetaShift & Original ERM & No & 83.30 & 69.60 & -- \\
MetaShift & Fixed \ncsp & No & 92.49 & 86.05 & 5.51 \\
MetaShift & Label-only selected & No & -- & 85.63 & 5.93 \\
MetaShift & WGA oracle & Yes & -- & 91.56 & 0 \\
\bottomrule
\end{tabular}
\end{table}

Across seven candidate selection runs, no run selected the no-intervention
option; the mean selected-versus-oracle WGA regret was $5.94$ points on
MetaShift, $6.31$ on Waterbirds, and $0$ on BAR, where the result is based on
two runs. These quantities are screening signals, not predictors of group
performance. If representative group labels or shifted validation data are
available, they should determine model selection.

\subsection{Pruning ratio and aggregation}

\begin{table}[h]
\centering
\small
\caption{Pruning-ratio sweep over the reported moderate and high-pruning
settings. Dashes denote combinations that were not measured.}
\label{tab:tau_sweep_revised}
\begin{tabular}{lrrrrrr}
\toprule
Dataset / metric & $\tau=.05$ & $\tau=.10$ & $\tau=.15$ & $\tau=.25$ & $\tau=.40$ & $\tau=.90$ \\
\midrule
BAR average & 89.79 & 89.64 & 89.79 & 89.64 & 90.71 & 80.92 \\
Waterbirds average & 96.19 & 96.82 & 95.92 & 97.11 & 96.68 & -- \\
Waterbirds WGA & 75.30 & 73.67 & 77.56 & 79.43 & 77.09 & 61.99 \\
MetaShift average & 92.03 & 92.15 & 91.80 & 92.49 & 92.03 & -- \\
MetaShift WGA & 86.44 & 84.97 & 83.52 & 86.05 & 86.06 & -- \\
\bottomrule
\end{tabular}
\end{table}

The moderate range is not sharply peaked, so $\tau=0.25$ is a fixed baseline,
not an estimate of the nuisance dimension or a universal optimum. The reported
$\tau=0.90$ cells show that aggressive pruning can remove useful evidence.

\begin{table}[h]
\centering
\small
\caption{Robust aggregation ablation. Mask overlap is measured against the
mean-based mask.}
\label{tab:robust_aggregation}
\begin{tabular}{llccc}
\toprule
Dataset & Aggregator & Accuracy & WGA & Mask overlap \\
\midrule
MetaShift & Mean & 92.49 & 86.05 & 1.000 \\
MetaShift & Median & 92.84 & 87.58 & 0.728 \\
MetaShift & 10\% trimmed mean & 92.03 & 87.55 & 0.853 \\
Waterbirds & Mean & 97.11 & 79.43 & 1.000 \\
Waterbirds & Median & 97.07 & 77.80 & 0.785 \\
BAR & Mean & 89.64 & -- & 1.000 \\
BAR & Median & 92.24 & -- & 0.817 \\
\bottomrule
\end{tabular}
\end{table}

The alternative aggregators change the selected masks but remain competitive.
The median improves MetaShift and BAR but lowers Waterbirds WGA, so no
aggregator is uniformly preferable and it must not be chosen using test-group
metrics.

\subsection{Coordinate basis and many-class stress tests}

\begin{table}[h]
\centering
\small
\caption{Orthogonal-basis stress test. For each orthogonal $Q$, replacing
$h$ by $Qh$ and $W$ by $WQ^\top$ preserves the original predictor exactly.}
\label{tab:rotation_stress}
\begin{tabular}{lccc}
\toprule
Dataset & Pre-\ncsp\ agreement & Native Avg./WGA & Rotated Avg./WGA \\
\midrule
MetaShift & 15/15 & 92.49/86.05 & 91.70/87.94 \\
Waterbirds & 10/10 & 97.11/79.43 & 97.27/77.13 \\
BAR & 10/10 & 89.64/-- & 91.66/-- \\
\bottomrule
\end{tabular}
\end{table}
\FloatBarrier

Post-intervention differences arise solely from the coordinate basis. \ncsp\
can exploit structure in native learned coordinates, but it does not identify an
intrinsic nuisance subspace. A preliminary MetaShift alignment analysis also
gave $77.5\pm17.7\%$ purity, sensitivity Gini $0.182$, and a negative
dissociation of $-13.23\pm0.21$ points; unlike the BAR and Waterbirds entries in
Table~\ref{tab:coordinate_purity}, this used a different probe and remains
preliminary.

\begin{table}[h]
\centering
\small
\caption{Joint class--context WGA on an unofficial 20-class, six-context
NICO++ fallback~\citep{zhang2023nico}. Each row is a single run.}
\label{tab:nico_stress}
\begin{tabular}{lcc}
\toprule
Method & ResNet-50 & ViT-B/16 \\
\midrule
ERM & 50.00 & 50.00 \\
Refit only & 60.00 & 50.00 \\
Random mask $+$ refit & 66.67 & 50.00 \\
Magnitude mask $+$ refit & 66.67 & 50.00 \\
\ncsp & 65.79 & 50.00 \\
\bottomrule
\end{tabular}
\end{table}
\FloatBarrier

The many-class experiment does not show a sensitivity-specific advantage:
equal-sparsity controls match or exceed \ncsp. Because this fallback is not the
official 60-class Track-1 release and has one run per backbone, it marks an
empirical boundary rather than settling large-class scaling.

\subsection{Practical interpretation of the diagnostics}
\label{subsec:practical_interpretation}

The ablations suggest a concrete workflow for applying \ncsp\ beyond the datasets studied here. First, train or obtain a standard ERM model and freeze its representation. Second, estimate $d_c$ using a modest per-class budget and a mild probe. Third, compare top-sensitive pruning against random or bottom-sensitive pruning on label-only validation data. If top-sensitive pruning preserves clean accuracy while bottom-sensitive pruning degrades it, the representation likely contains a removable brittle subspace. Finally, perform the constrained head refit and evaluate the resulting classifier on any available distribution-shift or group metric. This workflow uses group labels only for final reporting when such labels exist.

The diagnostic can falsify its own premise. If sensitive coordinates are not removable, then pruning them is likely to harm semantic prediction. If prediction stability does not improve after masking, then the selected coordinates may not control the relevant logits. If class-conditional and global masks behave similarly, then shortcut information may be shared across labels rather than class-specific. Treat these outcomes as evidence about the representation rather than as hyperparameter failures. In this sense, \ncsp\ is a representation audit as much as a debiasing intervention.

The constrained refit is essential to the evaluated pipeline: masking without
refitting performs poorly in Table~\ref{tab:component_controls}. At the same
time, refit-only and random-mask controls explain much of the ERM-to-\ncsp\
gain. Once a mask is fixed, the recovery problem is convex and cannot relearn a
masked connection, but the experiments do not show that sensitivity ranking is
uniformly the best way to choose that mask.

These diagnostics also clarify how to compare \ncsp\ with stronger baselines. Methods such as JTT, DEDIER, or PDE may obtain higher worst-group accuracy on particular datasets because they more directly optimize hard examples or group-robust behavior. \ncsp\ should therefore be evaluated as a lightweight post-hoc method with a small computational and annotation footprint. It does not dominate every worst-group benchmark. Its main advantage is that it exposes and removes a specific, interpretable failure mode of the final head when the stability--semantics gap is present.

\section{Scope, failure modes, and responsible use}
\label{app:failure_modes}

\ncsp\ can fail or give small gains in the following cases.

\begin{itemize}
  \item \textbf{Stable spurious cues.} If the nuisance cue does not change under the probe, sensitivity cannot separate it from semantic features, and \ncsp\ may leave the shortcut in place. Check the reverse-pruning and probe-dissociation diagnostics before using the intervention.

  \item \textbf{Sensitive semantic cues.} Fine-grained tasks can depend on texture, material, or local edges that carry real class information. Aggressive pruning removes this evidence and lowers accuracy. High sensitivity alone does not mark a feature as spurious.

  \item \textbf{Shortcuts outside the head, or not axis-aligned.} A head-only mask cannot remove a shortcut encoded through nonlinear interactions in the backbone, or one spread across many coordinates. This is the likely cause of the CelebA failure (Appendix~\ref{app:celeba_failure}).

  \item \textbf{Weak frozen representations.} \ncsp\ assumes the frozen representation already contains stable semantic coordinates. If ERM did not learn them, refitting the head cannot recover them.

  \item \textbf{Augmentation-trained backbones.} If the backbone was trained with augmentations close to the probe, such as Gaussian noise or color jitter, the sensitivity gap shrinks and \ncsp\ gains less. The model has already suppressed the instability the probe measures.

  \item \textbf{Nonlinear heads and intermediate layers.} The convexity guarantee needs a frozen representation and a linear head. The method does not cover nonlinear heads, intermediate-layer pruning, or input-space interventions. Local linearization of nonlinear heads and structured pruning of intermediate layers are separate directions for future work.

  \item \textbf{Per-sample masks.} A test-time mask for each input would need extra forward passes at inference and would be harder to reproduce. Class-conditional masks are more specific than one global mask and still keep sensitivity estimation offline.

  \item \textbf{Text benchmarks.} Text datasets such as CivilComments have different representation geometry and perturbation semantics. Applying \ncsp\ to them would need a new definition of label-preserving perturbations and coordinate sensitivity. We do not study text here.

  \item \textbf{Fairness.} Higher worst-group accuracy on benchmarks is not a fairness certificate. \ncsp\ prunes and refits the classifier head on a frozen visual representation. It does not prove causal invariance or remove all sources of bias. Deployed systems still need group-aware evaluation whenever group labels are available.
\end{itemize}

\end{document}